\documentclass[preprint,12pt]{elsarticle}
\biboptions{numbers,sort&compress}
\usepackage{array}
\usepackage{tabularx}

\usepackage{amsmath,amssymb,amsthm}

\newtheorem{coverageproposition}{Proposition}
\makeatletter
\theoremstyle{definition}

\@ifundefined{coverageassumption}{%
  \newtheorem{coverageassumption}{Assumption}
}{}

\@ifundefined{coveragedefinition}{%
  \newtheorem{coveragedefinition}{Definition}
}{}

\theoremstyle{plain}
\@ifundefined{coveragetheorem}{%
  \newtheorem{coveragetheorem}{Theorem}
}{}
\makeatother

\usepackage{amssymb}
\newcommand{\R}{\mathbb{R}}
\usepackage{amsmath}
\theoremstyle{remark}
\newtheorem{remark}{Remark}
\theoremstyle{plain}

\usepackage{graphicx}
\usepackage{booktabs}
\usepackage{xcolor}
\usepackage{xurl}
\usepackage{hyperref}
\usepackage{tikz}
\hypersetup{
    colorlinks=true,
    linkcolor=blue,
    citecolor=blue,
    urlcolor=blue,
    draft=false
}

\journal{Aerospace Science and Technology}

\begin{document}

\begin{frontmatter}
\title{From Theory to Flight: Learning-Based Deep and Decentralized Multi-UAS Coverage}

\author[ame]{Muhammad Junayed Hasan Zahed}
\author[cs]{Garegin Mazmanyan}
\author[ame]{Hossein Rastgoftar}

\affiliation[ame]{
    organization={Department of Aerospace and Mechanical
                  Engineering, University of Arizona},
    addressline={},
    city={Tucson},
    postcode={85721},
    state={AZ},
    country={USA}
}

\affiliation[cs]{
    organization={Department of Computer Science,
                  University of Arizona},
    addressline={},
    city={Tucson},
    postcode={85721},
    state={AZ},
    country={USA}
}

\begin{abstract}

This paper presents an experimental evaluation of a learning-based, deep and decentralized framework for multi-UAS coverage using physical aerial robots. The framework guides a team toward a spatial distribution that represents a target through local centroid estimation and online adaptation of communication weights. A two-layer leader--follower network connects the aircraft to four
fixed virtual leaders, with three defining a triangular boundary and one providing an interior reference. Each follower updates its desired position using information from its assigned neighbors,
linking target coverage to a sequence of local learning and
coordination tasks. The experiments were conducted in an indoor laboratory using Vicon position feedback and Crazyswarm2. The coordination algorithm operated on a ground station, while onboard controllers tracked the generated references. A synthetic target was used to evaluate convergence, reference tracking, and inter-agent separation. The flight supervisor accepted coverage after $29.2\,\mathrm{s}$ using
position error, estimated horizontal speed, cell validity, and a dwell
requirement. Experimental results support the feasibility of transferring the coverage framework from simulation to physical flight. 

\end{abstract}




\end{frontmatter}

\section{Introduction}

Coordinated aerial coverage requires a team of vehicles to distribute its motion according to spatial information rather than simply maintain a prescribed formation. Environmental monitoring, inspection, and search motivate coordination laws that can exploit local observations and a limited set of neighbor states. The underlying geometry can be simple while its physical realization remains demanding: reference motion must be compatible with vehicle dynamics, localization must be delivered reliably, and apparent convergence must be distinguished from a short-lived threshold crossing. Experimental evidence is therefore needed at the interfaces between the mathematical coverage rule and the flight system.

Rastgoftar's deep decentralized coverage framework~\cite{rastgoftar2025coverage} represents an unknown discrete target through a hierarchy of local mass centroids. Boundary leaders and an interior core define a leading polytope. Each follower observes a simplex whose vertices are supplied by its in-neighbors and changes its barycentric weights to represent the target centroid in that simplex. A feedforward graph connects these local operations across layers. The published theoretical and simulation study establishes the architecture and demonstrates a 57-agent configuration. Its extension to physical miniature aircraft requires addressing finite target membership, reference regularization, motion-capture delivery, radio communication, and the actual tracking properties of the selected flight controller.

This paper evaluates that extension in a physical ten-quadrotor flight. Four stationary coordinates act as virtual leaders, while ten Crazyflie vehicles implement the follower roles. A synthetic target cloud is stored by the coordination process, and cell membership is evaluated from measured neighbor positions. The experiment therefore combines physical vehicle motion with software-defined target observations. The distinction is substantive: it tests the geometric feedback mechanism and flight execution, but does not demonstrate onboard discovery of an unknown physical field. Likewise, the mathematical update has local information dependencies while a common ground computer executes the updates and supervises the fleet.

\subsection{Related work}

Coverage control has a long history in locational optimization and vector
quantization. Lloyd's least-squares formulation~\cite{lloyd1982} and the
centroidal Voronoi framework reviewed by Du et al.~\cite{du1999cvt}
establish the connection between representative locations and the centroids
of their assigned regions. Cort\'es et al.~\cite{cortes2004coverage}
developed this connection into distributed coverage laws for mobile
sensing networks, later extending the formulation to limited-range
interactions~\cite{cortes2005}.  The broader principles of coordination
with local information are developed in~\cite{bullo2009networks}, while
Schwager et al.~\cite{schwager2011unifying} relate geometric,
probabilistic, and potential-field deployment strategies through a common
optimization framework. The distinction examined here is
the geometry of the local assignment: each follower uses the triangle formed by three prescribed neighbors, and triangles belonging to different layers may overlap rather than partition the environment into disjoint Voronoi cells.

Subsequent research has addressed the sensing and environmental assumptions
that limit idealized coverage models. Pimenta et al.~\cite{pimenta2008heterogeneous}
consider heterogeneous sensor footprints and finite-size robots, while
Breitenmoser et al.~\cite{breitenmoser2010nonconvex} extend decentralized
Voronoi coverage to nonconvex polygonal environments. When the spatial
information is initially unknown, Schwager et al.~\cite{schwager2009}
combine coverage control with online estimation of an information-density
model. Biswal et al.~\cite{biswal2022density} instead use local population
density feedback to regulate agent distributions. Patel et
al.~\cite{patel2020urban} compare coverage strategies under the visibility
and motion restrictions imposed by urban buildings. These studies address
different sources of uncertainty and should be compared through their
specific observation models. In the present experiment, the target is a
finite, static point cloud. Local target observations are generated by
selecting points inside each neighbor triangle; physical target detection
is not part of the flight test.

Coverage also encompasses objectives that differ from convergence to a
stationary deployment. Coverage path planning seeks trajectories that
visit an area or volume, as reviewed by Galceran and
Carreras~\cite{galceran2013survey}. Ergodic methods relate the time spent
along a trajectory to a desired spatial distribution~\cite{mathew2011ergodic},
whereas persistent monitoring repeatedly services locations whose
information requirements evolve over time~\cite{smith2012persistent}. The objective considered here is to obtain a stationary representation
of a target through a layered agent configuration. Accordingly,
convergence error and the resulting spatial arrangement are the relevant coverage measures; swept-area completeness and revisit time describe different tasks.

The use of a network with several layers also warrants a distinction
between geometric weight adaptation and policy learning. Tolstaya et
al.~\cite{tolstaya2020gnn} learn decentralized swarm controllers using
graph neural networks and imitation learning. Khan et
al.~\cite{khan2020graph} use graph-based policy gradients to learn
controllers for large robot teams. In the coverage framework of
Rastgoftar~\cite{rastgoftar2025coverage}, the network instead describes a prescribed communication hierarchy, and its weights are updated from
local target centroids and neighbor positions. The evaluated implementation does not require a supervised training dataset, backpropagation, or a learned model of quadrotor dynamics. Its adaptation can be examined directly through the recorded geometry and weight histories. Consensus results for directed networks and delayed
communication~\cite{olfati2004} provide useful context for information propagation, although coverage requires a spatially distributed
configuration rather than agreement at a single location.

Barycentric representations also connect this work to affine formation
and continuum-deformation coordination. Zhao~\cite{zhao2018affine}
studies affine formation maneuvers, while Rastgoftar and
Kolmanovsky~\cite{rastgoftar2021affine,rastgoftar2021correction}
develop affine-transformation guidance with explicit geometric safety conditions. Eigen-decomposition provides a further way to describe and
constrain team deformation~\cite{rastgoftar2022continuum}. More recently,
Mazmanyan and Rastgoftar~\cite{mazmanyan2026affine} experimentally evaluate decentralized affine coordination with six quadcopters. Their followers use fixed communication weights to acquire motion
prescribed by moving leaders. Here, the leaders remain fixed,
and the weights change as followers update their local target centroids. The shared geometric representation makes affine coordination a useful
experimental reference, but its safety conditions must be assessed separately for the adaptive coverage law.

Transferring these coordination methods to aircraft introduces estimation, communication, and execution requirements that are absent from point-agent models. The aerial-swarm survey of Chung et al.~\cite{chung2018swarm}
discusses these challenges, and early microquadrotor
teams~\cite{kushleyev2012} demonstrate the importance of integrating trajectory generation with vehicle control. Crazyswarm~\cite{preiss2017crazyswarm}
and its ROS~2 implementation, Crazyswarm2~\cite{crazyswarm2}, provide infrastructure for coordinating multiple nanoquadrotors using shared
localization and radio communication. ROS~2 supplies the underlying software architecture~\cite{macenski2022}, including clock abstractions
for physical and simulated operation~\cite{rosclock}. In the present setup, local-information updates are evaluated on a common ground
station. This preserves the algorithm's prescribed neighbor dependencies, but the flight does not demonstrate independent onboard execution of
the coverage calculations. The measured range of update intervals is therefore reported alongside the nominal coordination rate.

Reference execution is a separate control problem. Geometric tracking on
$\mathrm{SE}(3)$~\cite{lee2011}, minimum-snap trajectory generation and
control~\cite{mellinger2011}, and Euler-angle-free flatness-based tracking~\cite{elasslouj2022tracking} provide established approaches to quadrotor motion control. The experimental configuration selects the
Mellinger controller through the Crazyflie firmware
interface~\cite{bitcrazecontrollers}. External localization, onboard state estimation~\cite{bitcrazestate}, and reference tracking consequently form distinct parts of the implementation. This distinction guides the
error analysis: horizontal coverage accuracy, three-dimensional command-tracking error, and altitude deviation are evaluated separately,
since an accurate planar configuration alone does not establish accurate flight-reference execution.

Finally, close-proximity operation requires attention to both aerodynamic coupling and collision avoidance. Neural-Swarm2~\cite{shi2022neuralswarm}
incorporates learned interaction models into multirotor planning and
control, illustrating why isolated-vehicle models can be insufficient for tightly spaced flight. The present experiment records altitude and tracking deviations but does not identify their aerodynamic causes. Control-barrier-function formulations~\cite{ames2017} and multirobot safety certificates~\cite{wang2017} address collision avoidance by
constraining admissible control inputs. The evaluated coverage node uses a different mechanism: it monitors operational limits and requests
landing when a violation is detected. Against this background, the contribution of this paper is a hardware evaluation of the layered coverage mechanism, supported by reconstructed weight updates, tracking measurements,
and separation histories.

\subsection{Contributions}
\label{sec:contributions}

This paper translates the deep and decentralized coverage
framework~\cite{rastgoftar2025coverage} into a physical flight
experiment. The main contributions are as follows.

\begin{enumerate}
    \item \textbf{Translation of layered coverage to physical flight:}
    We realize the framework using ten Crazyflie quadrotors and four
    stationary virtual leaders. The implementation integrates local
    centroid calculations and adaptive barycentric weights with
    motion-capture feedback, constrained reference generation, and
    onboard flight control. A common ground station executes the
    prescribed local information dependencies. 
    \item \textbf{Convergence and experimental validation:} We establish conditional coverage convergence under constrained reference generation and evaluate coverage acquisition, command tracking, communication weight adaptation, and station-keeping performance through physical flight experiments. 
    \item \textbf{Assessment of implementation assumptions and operating
    limits:}
    We examine cell occupancy, barycentric-weight consistency, and sampled
    intervehicle separation. These measurements
    identify practical limitations and establish the scope of the
    experimental evidence supporting the theoretical framework.
\end{enumerate}

\subsection{Outline}

The remainder of this paper is organized as follows.
Section~\ref{sec:problem} introduces the communication hierarchy, local centroid references, barycentric weights, and desired coverage
configuration. Section~\ref{sec:coverage_approach} presents the reference generator, onboard tracking implementation, and conditional convergence analysis. The experimental platform and flight protocol
are described in Section~\ref{sec:setup}. Experimental results, including tracking performance, coverage acquisition, weight
adaptation, and sampled intervehicle separation, are reported in
Section~\ref{sec:results}. Section~\ref{sec:discussion} discusses the findings, limitations, and future experimental work.
Finally, Section~\ref{sec:conclusion} concludes the paper.

\section{Preliminaries}\label{sec:problem}

We adopt the DNN-inspired decentralized coverage framework of~\cite{rastgoftar2025coverage}, in which  network nodes represent agents and communication weights are adapted online using local target centroids and neighbor positions. Unlike conventional DNNs, learning is realized through geometric weight adaptation rather than backpropagation.

\subsection{Agent configuration and information graph}
\label{sec:agents_cells}
\label{sec:coverage_network_representation}

Consider an agent set $\mathcal V=\mathcal L\cup\mathcal F$, where
$\mathcal L\cap\mathcal F=\varnothing$. For the evaluated configuration,
\begin{equation}
\mathcal L=\{B_1,B_2,B_3,C\},\qquad
\mathcal F=\{Q_1,\ldots,Q_{10}\}.
\end{equation}
The leaders are fixed virtual anchors; only the followers are aircraft.
Let $r_i(t)=(x_i(t),y_i(t))^T\in\mathbb R^2$ denote an agent's horizontal
position. The virtual leaders satisfy $r_j(t)=p_j$, $j\in\mathcal L$,
with prescribed constant coordinates. The boundary anchors define
\begin{equation}
\mathcal T=\operatorname{conv}\{p_{B_1},p_{B_2},p_{B_3}\},
\qquad p_C\in\operatorname{int}(\mathcal T),
\end{equation}
where $\operatorname{conv}$ and $\operatorname{int}$ denote convex hull
and interior, respectively.

Information dependencies are described by a directed graph
$\mathcal G=(\mathcal V,\mathcal E)$. An edge $(j,i)\in\mathcal E$
means that follower $i$ uses the position of agent $j$. Its in-neighbor
set is $\mathcal N_i=\{j:(j,i)\in\mathcal E\}$. The two follower
layers are
\begin{equation}
\mathcal F_1=\{Q_1,Q_2,Q_3\},\qquad
\mathcal F_2=\{Q_4,\ldots,Q_{10}\}.
\end{equation}

\begin{coverageassumption}
\label{ass:coverage_graph}
The leaders have no in-neighbors. Each follower has three prescribed
in-neighbors, with
\begin{equation}
\begin{aligned}
|\mathcal N_i|&=3, &&i\in\mathcal F,\\
\mathcal N_i&\subseteq\mathcal L, &&i\in\mathcal F_1,\\
\mathcal N_i&\subseteq\mathcal L\cup\mathcal F_1,
&&i\in\mathcal F_2.
\end{aligned}
\end{equation}
The neighbor sets remain fixed during coverage.
\end{coverageassumption}

Information flows from the anchors to the first follower layer and
from both groups to the second layer. The graph is therefore
acyclic. The layers describe which positions each follower uses;
they do not require one layer to finish moving before the next
starts.

\paragraph{Construction from the initial configuration}
We use the planar specialization of Algorithm~1 and
Definitions~5--8 of~\cite[Sec.~III-A]{rastgoftar2025coverage}.
Let $a_i\in\mathbb R^2$ denote the initial position of agent $i$,
with $a_j=p_j$ for $j\in\mathcal L$. For a noncollinear vertex
triple $H\subset\mathcal V$, define
\begin{equation}
\begin{aligned}
T_H &= \operatorname{conv}\{a_h:h\in H\},\\
\operatorname{CONT}(H;\mathcal U)
    &= \{i\in\mathcal U:a_i\in T_H\},
\end{aligned}
\label{eq:graph_construction_candidates}
\end{equation}
where $\mathcal U$ is the set of unassigned followers. Initially
$\mathcal U=\mathcal F$, and the first layer is built from
\begin{equation}
\mathcal O_1=\bigl\{\{B_1,B_2,C\},\,\{B_2,B_3,C\},\,
                    \{B_3,B_1,C\}\bigr\}.
\label{eq:graph_construction_initial}
\end{equation}

At layer $\ell$, process each $H\in\mathcal O_\ell$ with a
nonempty candidate set. Select the follower
\begin{equation}
i_H \in
\arg\min_{i\in\operatorname{CONT}(H;\mathcal U)}
           \sum_{h\in H}\|a_i-a_h\|_2 .
\label{eq:graph_construction_mentee}
\end{equation}
Assign $i_H$ to $\mathcal F_\ell$, set $\mathcal N_{i_H}=H$,
insert edges $(h,i_H)$ for $h\in H$, and remove $i_H$ from
$\mathcal U$. The implementation breaks ties by the lowest
follower index. For the interior selections here, replacing each
vertex in turn by $i_H$ gives three smaller triangular cells:
\begin{equation}
\operatorname{EXPAND}(H,i_H)
 = \bigl\{(H\setminus\{h\})\cup\{i_H\}:h\in H\bigr\}.
\label{eq:graph_construction_expand}
\end{equation}
The union of these expansion sets forms $\mathcal O_{\ell+1}$.
Cells with no eligible follower are skipped. The construction
ends when all followers are assigned. If no cells remain and
$\mathcal U\ne\varnothing$, the procedure has not found a
complete graph for that initial placement. Before flight, we verified that the constructed graph assigned every follower to a layer and specified three in-neighbors for each.

\begin{figure}[!h]
\centering
\resizebox{0.98\linewidth}{!}{
\begin{tikzpicture}[
  font=\small,
  first/.style={circle,draw=blue!65!black,fill=blue!8},
  second/.style={circle,draw=teal!75!black,fill=teal!9},
  boundarynode/.style={circle,draw=black!75,fill=black!5},
  core/.style={circle,draw=orange!68!black,fill=orange!16},
  point/.style={inner sep=0pt,minimum size=4.4pt,line width=.65pt},
  neuron/.style={minimum size=5.8mm,inner sep=0pt,line width=.65pt,
                  font=\scriptsize},
  depone/.style={->,draw=blue!63!black,line width=.57pt,>=stealth,
                 shorten >=.6pt,shorten <=.6pt},
  deptwo/.style={->,draw=teal!72!black,line width=.52pt,>=stealth,
                 shorten >=.6pt,shorten <=.6pt},
  copy/.style={->,draw=black!70,dashed,line width=.56pt,>=stealth},
  panel/.style={font=\small\bfseries,anchor=west,inner sep=0pt}
]
\useasboundingbox (0,0) rectangle (13.5,11.88);
\node[panel] at (.1,11.61) {(a) Initial positions and directed links};
\begin{scope}[shift={(4.39,7.90)},x=1cm,y=1cm]
\coordinate (aB1) at (1.850000,-2.284679);
\coordinate (aB2) at (1.850000,3.084679);
\coordinate (aB3) at (-2.800000,0.400000);
\coordinate (aC) at (0.300000,0.400000);
\coordinate (aQ1) at (1.713740,-0.161650);
\coordinate (aQ2) at (-0.054820,1.312670);
\coordinate (aQ3) at (-0.109110,-0.051880);
\coordinate (aQ4) at (1.621790,1.828960);
\coordinate (aQ5) at (1.437110,-1.080220);
\coordinate (aQ6) at (-1.276210,0.697250);
\coordinate (aQ7) at (1.016230,1.867210);
\coordinate (aQ8) at (-0.910340,-0.264950);
\coordinate (aQ9) at (0.803460,-0.827740);
\coordinate (aQ10) at (-0.962750,0.317880);
\draw[black!14,step=1] (-3,-2) grid (2,3);
\draw[black!15] (-3.1,-2.7) rectangle (2.25,3.45);
\draw[black!50,line width=.75pt] (aB1)--(aB2)--(aB3)--cycle;
\draw[black!35,line width=.45pt] (aB1)--(aC)--(aB2) (aB3)--(aC);
\foreach \v in {-3,-2,-1,0,1,2}{
 \draw[black!45] (\v,-2.70)--++(0,-.08)
 node[below,inner sep=1pt,font=\scriptsize] {$\v$};}
\foreach \v in {-2,-1,0,1,2,3}{
 \draw[black!45] (-3.1,\v)--++(-.08,0)
 node[left,inner sep=1pt,font=\scriptsize] {$\v$};}
\node[font=\footnotesize] at (-.4,-3.43) {$x$ (m)};
\node[font=\footnotesize,rotate=90] at (-3.73,.4) {$y$ (m)};
\node[boundarynode,point] (gB1) at (aB1) {};
\node[boundarynode,point] (gB2) at (aB2) {};
\node[boundarynode,point] (gB3) at (aB3) {};
\node[core,point] (gC) at (aC) {};
\node[first,point] (gQ1) at (aQ1) {};
\node[first,point] (gQ2) at (aQ2) {};
\node[first,point] (gQ3) at (aQ3) {};
\node[second,point] (gQ4) at (aQ4) {};
\node[second,point] (gQ5) at (aQ5) {};
\node[second,point] (gQ6) at (aQ6) {};
\node[second,point] (gQ7) at (aQ7) {};
\node[second,point] (gQ8) at (aQ8) {};
\node[second,point] (gQ9) at (aQ9) {};
\node[second,point] (gQ10) at (aQ10) {};
\draw[depone,opacity=.84] (gB1) -- (gQ1);
\draw[depone,opacity=.84] (gB2) -- (gQ1);
\draw[depone,opacity=.84] (gC) -- (gQ1);
\draw[depone,opacity=.84] (gB2) -- (gQ2);
\draw[depone,opacity=.84] (gB3) -- (gQ2);
\draw[depone,opacity=.84] (gC) -- (gQ2);
\draw[depone,opacity=.84] (gB3) -- (gQ3);
\draw[depone,opacity=.84] (gB1) -- (gQ3);
\draw[depone,opacity=.84] (gC) -- (gQ3);
\draw[deptwo,opacity=.84] (gB2) -- (gQ4);
\draw[deptwo,opacity=.84] (gC) -- (gQ4);
\draw[deptwo,opacity=.84] (gQ1) -- (gQ4);
\draw[deptwo,opacity=.84] (gC) -- (gQ5);
\draw[deptwo,opacity=.84] (gB1) -- (gQ5);
\draw[deptwo,opacity=.84] (gQ1) -- (gQ5);
\draw[deptwo,opacity=.84] (gB3) -- (gQ6);
\draw[deptwo,opacity=.84] (gC) -- (gQ6);
\draw[deptwo,opacity=.84] (gQ2) -- (gQ6);
\draw[deptwo,opacity=.84] (gC) -- (gQ7);
\draw[deptwo,opacity=.84] (gB2) -- (gQ7);
\draw[deptwo,opacity=.84] (gQ2) -- (gQ7);
\draw[deptwo,opacity=.84] (gB3) -- (gQ8);
\draw[deptwo,opacity=.84] (gB1) -- (gQ8);
\draw[deptwo,opacity=.84] (gQ3) -- (gQ8);
\draw[deptwo,opacity=.84] (gB1) -- (gQ9);
\draw[deptwo,opacity=.84] (gC) -- (gQ9);
\draw[deptwo,opacity=.84] (gQ3) -- (gQ9);
\draw[deptwo,opacity=.84] (gC) -- (gQ10);
\draw[deptwo,opacity=.84] (gB3) -- (gQ10);
\draw[deptwo,opacity=.84] (gQ3) -- (gQ10);
\node[above right,font=\scriptsize,inner sep=.5pt,fill=white,fill opacity=.92,text opacity=1] at (gB1.north east) {$B_{1}$};
\node[above right,font=\scriptsize,inner sep=.5pt,fill=white,fill opacity=.92,text opacity=1] at (gB2.north east) {$B_{2}$};
\node[above left,font=\scriptsize,inner sep=.5pt,fill=white,fill opacity=.92,text opacity=1] at (gB3.north west) {$B_{3}$};
\node[above right,font=\scriptsize,inner sep=.5pt,fill=white,fill opacity=.92,text opacity=1] at (gC.north east) {$C$};
\node[left,font=\scriptsize,inner sep=.5pt,fill=white,fill opacity=.92,text opacity=1] at (gQ1.west) {$Q_{1}$};
\node[above left,font=\scriptsize,inner sep=.5pt,fill=white,fill opacity=.92,text opacity=1] at (gQ2.north west) {$Q_{2}$};
\node[below,font=\scriptsize,inner sep=.5pt,fill=white,fill opacity=.92,text opacity=1] at (gQ3.south) {$Q_{3}$};
\node[right,font=\scriptsize,inner sep=.5pt,fill=white,fill opacity=.92,text opacity=1] at (gQ4.east) {$Q_{4}$};
\node[right,font=\scriptsize,inner sep=.5pt,fill=white,fill opacity=.92,text opacity=1] at (gQ5.east) {$Q_{5}$};
\node[above,font=\scriptsize,inner sep=.5pt,fill=white,fill opacity=.92,text opacity=1] at (gQ6.north) {$Q_{6}$};
\node[above left,font=\scriptsize,inner sep=.5pt,fill=white,fill opacity=.92,text opacity=1] at (gQ7.north west) {$Q_{7}$};
\node[below left,font=\scriptsize,inner sep=.5pt,fill=white,fill opacity=.92,text opacity=1] at (gQ8.south west) {$Q_{8}$};
\node[below left,font=\scriptsize,inner sep=.5pt,fill=white,fill opacity=.92,text opacity=1] at (gQ9.south west) {$Q_{9}$};
\node[above left,font=\scriptsize,inner sep=.5pt,fill=white,fill opacity=.92,text opacity=1] at (gQ10.north west) {$Q_{10}$};
\end{scope}
\node[font=\footnotesize\bfseries,anchor=west] at (7.52,9.29) {Legend};
\node[boundarynode,point] at (7.70,8.84) {};
\node[core,point] at (7.70,8.44) {};
\node[first,point] at (7.70,8.04) {};
\node[second,point] at (7.70,7.64) {};
\node[font=\footnotesize,anchor=west] at (7.88,8.84) {Virtual boundary leader};
\node[font=\footnotesize,anchor=west] at (7.88,8.44) {Virtual core};
\node[font=\footnotesize,anchor=west] at (7.88,8.04) {First-layer follower};
\node[font=\footnotesize,anchor=west] at (7.88,7.64) {Second-layer follower};
\draw[depone] (7.61,7.10)--(8.30,7.10);
\node[font=\footnotesize,anchor=west] at (8.42,7.10) {Link into layer 1};
\draw[deptwo] (7.61,6.70)--(8.30,6.70);
\node[font=\footnotesize,anchor=west] at (8.42,6.70) {Link into layer 2};
\draw[copy] (7.61,6.30)--(8.30,6.30);
\node[font=\footnotesize,anchor=west] at (8.42,6.30) {Identity link in (b)};
\draw[black!15] (.1,4.38)--(13.37,4.38);
\node[panel] at (.1,4.07) {(b) Feedforward network representation};

\begin{scope}[
  shift={(-1.22,0)},
  canonical/.style={circle,draw=black!78,fill=white,line width=.7pt,
                    minimum size=5.7mm,inner sep=0pt,font=\scriptsize},
  virtual/.style={canonical},
  dynamic/.style={canonical,draw=red!67!black},
  vinput/.style={draw=black!35,fill=black!3,rounded corners=1.5pt,
                inner sep=4pt,align=center,font=\scriptsize}
]
\node[virtual] (n0B1) at (6.06,3.31) {$B_{1}$};
\node[virtual] (n0B2) at (7.38,3.31) {$B_{2}$};
\node[virtual] (n0B3) at (8.70,3.31) {$B_{3}$};
\node[virtual] (n0C) at (10.02,3.31) {$C$};
\node[virtual] (n1B1) at (3.68,1.96) {$B_{1}$};
\node[virtual] (n1B2) at (5.11,1.96) {$B_{2}$};
\node[virtual] (n1B3) at (6.54,1.96) {$B_{3}$};
\node[virtual] (n1C) at (7.97,1.96) {$C$};
\node[dynamic] (n1Q1) at (9.40,1.96) {$Q_{1}$};
\node[dynamic] (n1Q2) at (10.83,1.96) {$Q_{2}$};
\node[dynamic] (n1Q3) at (12.26,1.96) {$Q_{3}$};
\node[dynamic] (n2Q4) at (3.02,0.50) {$Q_{4}$};
\node[dynamic] (n2Q5) at (4.67,0.50) {$Q_{5}$};
\node[dynamic] (n2Q6) at (6.32,0.50) {$Q_{6}$};
\node[dynamic] (n2Q7) at (7.97,0.50) {$Q_{7}$};
\node[dynamic] (n2Q8) at (9.62,0.50) {$Q_{8}$};
\node[dynamic] (n2Q9) at (11.27,0.50) {$Q_{9}$};
\node[dynamic] (n2Q10) at (12.92,0.50) {$Q_{10}$};
\node[vinput] at (3.51,3.31)
  {Fixed leader signals\\[-.2ex]$r_j(t)=p_j$};
\draw[copy] (n0B1) -- (n1B1);
\draw[copy] (n0B2) -- (n1B2);
\draw[copy] (n0B3) -- (n1B3);
\draw[copy] (n0C) -- (n1C);
\draw[depone,opacity=.77] (n0B1) -- (n1Q1);
\draw[depone,opacity=.77] (n0B2) -- (n1Q1);
\draw[depone,opacity=.77] (n0C) -- (n1Q1);
\draw[depone,opacity=.77] (n0B2) -- (n1Q2);
\draw[depone,opacity=.77] (n0B3) -- (n1Q2);
\draw[depone,opacity=.77] (n0C) -- (n1Q2);
\draw[depone,opacity=.77] (n0B3) -- (n1Q3);
\draw[depone,opacity=.77] (n0B1) -- (n1Q3);
\draw[depone,opacity=.77] (n0C) -- (n1Q3);
\draw[deptwo,opacity=.77] (n1B2) -- (n2Q4);
\draw[deptwo,opacity=.77] (n1C) -- (n2Q4);
\draw[deptwo,opacity=.77] (n1Q1) -- (n2Q4);
\draw[deptwo,opacity=.77] (n1C) -- (n2Q5);
\draw[deptwo,opacity=.77] (n1B1) -- (n2Q5);
\draw[deptwo,opacity=.77] (n1Q1) -- (n2Q5);
\draw[deptwo,opacity=.77] (n1B3) -- (n2Q6);
\draw[deptwo,opacity=.77] (n1C) -- (n2Q6);
\draw[deptwo,opacity=.77] (n1Q2) -- (n2Q6);
\draw[deptwo,opacity=.77] (n1C) -- (n2Q7);
\draw[deptwo,opacity=.77] (n1B2) -- (n2Q7);
\draw[deptwo,opacity=.77] (n1Q2) -- (n2Q7);
\draw[deptwo,opacity=.77] (n1B3) -- (n2Q8);
\draw[deptwo,opacity=.77] (n1B1) -- (n2Q8);
\draw[deptwo,opacity=.77] (n1Q3) -- (n2Q8);
\draw[deptwo,opacity=.77] (n1B1) -- (n2Q9);
\draw[deptwo,opacity=.77] (n1C) -- (n2Q9);
\draw[deptwo,opacity=.77] (n1Q3) -- (n2Q9);
\draw[deptwo,opacity=.77] (n1C) -- (n2Q10);
\draw[deptwo,opacity=.77] (n1B3) -- (n2Q10);
\draw[deptwo,opacity=.77] (n1Q3) -- (n2Q10);
\end{scope}
\end{tikzpicture}}
\caption{Experimental communication graph and its feedforward
representation. (a) The four virtual leaders and ten
followers at their initial positions. Gray lines outline the three initial triangles; arrows point from each in-neighbor to its follower.
(b) The same 30 dependencies arranged by network stage. Dashed unit-weight links copy the four virtual leader signals into the
hidden stage.}
\label{fig:coverage_dnn_layers}
\end{figure}
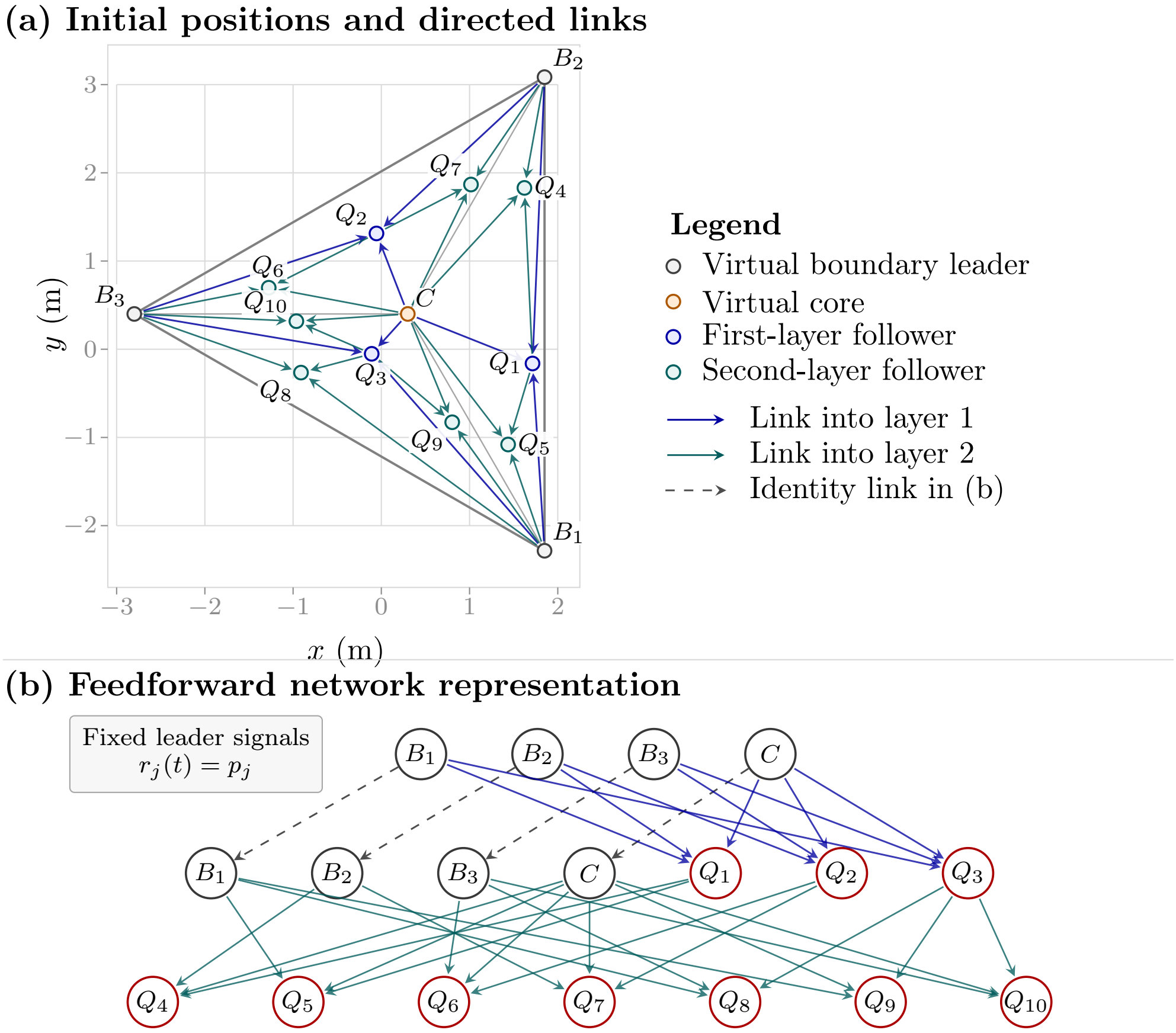

For example, $\{B_1,B_2,C\}$ selects $Q_1$ in the first layer.
Two of the resulting triangles, $\{B_2,C,Q_1\}$ and
$\{C,B_1,Q_1\}$, select $Q_4$ and $Q_5$ in the second layer.
Reapplying the rule to measured preflight positions reproduced
all ten prescribed neighbor lists in Table~\ref{tab:graph}.
Figure~\ref{fig:coverage_dnn_layers}(a) shows the 30 directed
links at the first logged ground positions. These links remain
fixed during flight, while the local observation triangles move
with their vertices.

\subsection{Feedforward coverage network}
\label{sec:coverage_dnn}

The TCNS formulation distinguishes the layers of the communication
graph from the layers of the associated neural network
\cite[Sec.~II-A, Eqs.~(4)--(7)]{rastgoftar2025coverage}.
The sets $\mathcal L$, $\mathcal F_1$, and $\mathcal F_2$ are
disjoint groups of agents. The network stages, which include any
position signals copied forward, are
\begin{equation}
\mathcal W_0=\mathcal L,\qquad
\mathcal W_1=\mathcal L\cup\mathcal F_1,\qquad
\mathcal W_2=\mathcal F_2.
\label{eq:coverage_dnn_layers}
\end{equation}
At stage~1 each leader has a single unit-weight identity link from
stage~0. A follower $i\in\mathcal F_\ell$ enters at stage $\ell$ and
receives three signals indexed by $\mathcal N_i\subseteq\mathcal W_{\ell-1}$.

Let $R_\ell(t)$ and $R_{\ell,d}(t)$ stack, as rows, the actual
and locally desired planar positions of the followers in layer
$\ell=1,2$, and let $R_L$ stack the fixed leader positions.
The incoming weighted signals are
\begin{equation}
\begin{aligned}
\begin{bmatrix}R_L\\R_{1,d}\end{bmatrix}
&=\begin{bmatrix}I_4\\ W_{1L}(t)\end{bmatrix}R_L,\\
R_{2,d}
&=\begin{bmatrix}W_{2L}(t)&W_{21}(t)\end{bmatrix}
  \begin{bmatrix}R_L\\R_1\end{bmatrix}.
\end{aligned}
\label{eq:coverage_dnn_maps}
\end{equation}
Here $W_{1L}\in\mathbb R^{3\times4}$,
$W_{2L}\in\mathbb R^{7\times4}$, and $W_{21}\in\mathbb R^{7\times3}$.
In each follower row, the only permitted entries are the three
weights $w_{ij}$ on the prescribed links. For example, $Q_4$
combines the copied positions of $B_2$ and $C$ with the actual
position of $Q_1$.

Figure~\ref{fig:coverage_dnn_layers}(b) shows the same dependencies
with the position signals arranged by stage. The copied leader
signals and the measured first-layer positions are the inputs to
the second follower layer.

\subsection{Local target observations and barycentric references}
\label{sec:adaptive_barycentric}

Let $\mathcal D=\{d_1,\ldots,d_{n_d}\}\subseteq\mathcal T$ be a
finite, static target set with equal point masses.

\begin{coveragedefinition}
\label{def:coverage_cell_centroid}
The observation cell of follower $i$ is the closed neighbor triangle
\begin{equation}
\mathcal C_i(t)=\operatorname{conv}\{r_j(t):j\in\mathcal N_i\}
\label{eq:cell}
\end{equation}
with target subset and equal-mass centroid
\begin{equation}
\begin{aligned}
\mathcal D_i(t)&=\mathcal D\cap\mathcal C_i(t),\\
c_i(t)&=\frac{1}{|\mathcal D_i(t)|}
\sum_{d\in\mathcal D_i(t)}d.
\end{aligned}
\label{eq:centroid}
\end{equation}
The centroid is defined when $\mathcal D_i(t)$ is nonempty.
\end{coveragedefinition}

Observation cells at different layers can overlap, so they need not
form a partition of the target cloud. The local law uses the neighbor
positions and the points in the corresponding cell. In the flight
implementation, the ground station obtains those points by masking a
stored synthetic target cloud.

\begin{coveragedefinition}
\label{def:coverage_augmented_matrix}
For an ordering $\mathcal N_i=\{j_1,j_2,j_3\}$, define
\begin{equation}
A_i(r(t))=
\begin{bmatrix}
x_{j_1}(t)&x_{j_2}(t)&x_{j_3}(t)\\
y_{j_1}(t)&y_{j_2}(t)&y_{j_3}(t)\\
1&1&1
\end{bmatrix},\qquad
b_i(t)=\begin{bmatrix}c_i(t)\\1\end{bmatrix}.
\label{eq:augmented_neighbor_matrix}
\end{equation}
The entries of $w_i$ follow this neighbor ordering.
\end{coveragedefinition}

\begin{coveragetheorem}
\label{prop:coverage_barycentric}
\label{thm:coverage_barycentric}
If $\mathcal C_i(t)$ is nondegenerate and $\mathcal D_i(t)$ is
nonempty, the centroid has unique barycentric coordinates
\begin{equation}
\begin{aligned}
w_i(t)&=A_i(r(t))^{-1}b_i(t),\\
r_{i,d}(t)&=\sum_{j\in\mathcal N_i}w_{ij}(t)r_j(t)=c_i(t).
\end{aligned}
\label{eq:weights}
\end{equation}
These coordinates are nonnegative and sum to one. They are all strictly
positive if and only if $c_i(t)$ lies in the triangle's interior.
\end{coveragetheorem}

\begin{proof}
The three noncollinear vertices make $A_i$ invertible, so
\eqref{eq:weights} gives a unique set of weights that represents the centroid and sums to one. The centroid is the average of the target points in the cell. Since the triangle is convex, this average lies in the triangle and its barycentric weights are nonnegative. All three weights are positive exactly when the centroid lies strictly inside the triangle.
\end{proof}

A nonempty target subset therefore guarantees that the centroid is defined. If all its points lie on one edge, the centroid lies on that edge and the opposite vertex has zero weight. The weights are
recomputed from~\eqref{eq:weights} using the current neighbor positions and local centroid.

\paragraph{Centroid Jump} Finite target membership also makes the centroid potentially
discontinuous. If one point $d$ enters a cell containing $m$ points with centroid $c$, while all other memberships remain unchanged, then
\begin{equation}
c^+-c=\frac{d-c}{m+1}.
\label{eq:pointentry}
\end{equation}
For one departing point, the change is $(c-d)/(m-1)$ when $m=|\mathcal D_i(t)|>1$.
These relations explain why centroid jumps can occur during smooth neighbor motion and motivate the reference shaping described in the Section \ref{sec:coverage_approach}.

\subsection{Desired configuration and network representation}
\label{sec:offline_equilibrium}

For fixed anchors, construct the desired configuration recursively
in layer order~\cite{rastgoftar2025coverage}:
\begin{equation}
\begin{aligned}
\overline{\mathcal C}_i
&=\operatorname{conv}\{p_j:j\in\mathcal N_i\},\\
\overline{\mathcal D}_i&=\mathcal D\cap\overline{\mathcal C}_i,\\
p_i&=\frac{1}{|\overline{\mathcal D}_i|}
\sum_{d\in\overline{\mathcal D}_i}d.
\end{aligned}
\label{eq:equilibrium}
\end{equation}
This recursion is well defined when every equilibrium triangle is
nondegenerate and its target subset is nonempty. Its barycentric weights
satisfy
\begin{equation}
\begin{aligned}
\overline w_i&=A_i(p)^{-1}\begin{bmatrix}p_i\\1\end{bmatrix},\\
p_i&=\sum_{j\in\mathcal N_i}\overline w_{ij}p_j,
\qquad\sum_{j\in\mathcal N_i}\overline w_{ij}=1.
\end{aligned}
\label{eq:equilibrium_weights}
\end{equation}

The equilibrium weights $\overline w_i$ depend on the target cloud and the recursively defined geometry. During coverage, $w_i(t)$ changes with the local centroid and neighbor positions.

\begin{coveragedefinition}
\label{def:coverage_network_matrices}
Let $R_L\in\mathbb R^{4\times2}$ collect the anchors as rows, and let
$R_F(t)\in\mathbb R^{10\times2}$ collect follower positions in layer
order. Define $W_{FL}(t)\in\mathbb R^{10\times4}$ and
$W_{FF}(t)\in\mathbb R^{10\times10}$ by placing $w_{ij}(t)$ on the
prescribed leader and follower links, respectively, with zeros elsewhere.
Let $R_{F,d}(t)$ collect the centroid references as rows. These matrices
satisfy
\begin{equation}
R_{F,d}(t)=W_{FL}(t)R_L+W_{FF}(t)R_F(t),
\label{eq:network}
\end{equation}
where row $i$ of $R_{F,d}$ equals $c_i(t)^T$. The graph gives
\begin{equation}
W_{FF}(t)=
\begin{bmatrix}
\mathbf 0_{3\times3}&\mathbf 0_{3\times7}\\
W_{21}(t)&\mathbf 0_{7\times7}
\end{bmatrix},\qquad W_{FF}(t)^2=0.
\end{equation}

At the desired configuration, both the follower positions and centroid references equal $P_F$. Therefore,
\begin{equation}
P_F=\overline W_{FL}R_L+\overline W_{FF}P_F.
\end{equation}
An overbar denotes evaluation at the desired configuration, and $P_F$
collects the corresponding follower positions.
\end{coveragedefinition}

\begin{coveragetheorem}
\label{thm:coverage_equilibrium_representation}
Under Assumption~\ref{ass:coverage_graph}, suppose the equilibrium
cells are nondegenerate and their target subsets are nonempty. With the
equilibrium weights in~\eqref{eq:equilibrium_weights},
\begin{equation}
\begin{aligned}
P_F&=(I_{10}-\overline W_{FF})^{-1}\overline W_{FL}R_L\\
&=(I_{10}+\overline W_{FF})\overline W_{FL}R_L.
\end{aligned}
\label{eq:finitecascade}
\end{equation}
Moreover, $H=(I_{10}+\overline W_{FF})\overline W_{FL}$ is
nonnegative and each of its rows sums to one.
\end{coveragetheorem}

\begin{proof}
At the desired configuration, $R_{F,d}=R_F=P_F$ in~\eqref{eq:network}.
Thus $(I_{10}-\overline W_{FF})P_F=\overline W_{FL}R_L$.
The hierarchical graph gives $\overline W_{FF}^{\,2}=0$, so
$(I_{10}-\overline W_{FF})^{-1}=I_{10}+\overline W_{FF}$,
which proves~\eqref{eq:finitecascade}. Nonnegativity follows from
Theorem~\ref{thm:coverage_barycentric}. Let $\mathbf 1_m$ denote the
$m$-vector of ones. The unit sums of the local weights give
\begin{equation}
\overline W_{FL}\mathbf 1_4+
\overline W_{FF}\mathbf 1_{10}=\mathbf 1_{10}.
\end{equation}
Consequently,
\begin{equation}
\begin{aligned}
H\mathbf 1_4
&=(I_{10}+\overline W_{FF})
(I_{10}-\overline W_{FF})\mathbf 1_{10}\\
&=\mathbf 1_{10}.
\end{aligned}
\end{equation}
\end{proof}

Each equilibrium follower position is therefore a convex combination
of anchors. This identity characterizes the desired geometry for the equilibrium
weights. Convergence of the online configuration also requires the
reference and tracking arguments in Section~\ref{sec:convergence_scope}.

\section{Approach}
\label{sec:coverage_approach}

The objective of the multi-UAS coverage mission is not
limited to asymptotic convergence to the target-dependent
equilibrium configuration. Practical flight requires
acquisition of the desired configuration within a
prescribed time interval, sustained satisfaction of the
coverage requirements, geometric feasibility of the local
learning process, and intervehicle separation throughout
the active mission.
\subsection{Formal Mission Specifications}
\label{sec:formal_mission_specifications}
Let $\mathbb{T}=\{t_0,t_1,\ldots,t_K\}$ denote the
timestamped sequence of coordination updates. We employ
bounded temporal-logic specifications with the syntax
\begin{equation}
\begin{aligned}
\phi ::= {}&
\pi \mid \neg\phi
\mid \phi_1\land\phi_2
\mid \phi_1\lor\phi_2\\
&\mid \phi_1\rightarrow\phi_2
\mid \bigcirc\phi
\mid \Box_{[a,b]}\phi
\mid \Diamond_{[a,b]}\phi,
\end{aligned}
\label{eq:coverage_ltl_syntax}
\end{equation}
where $\pi$ denotes an atomic proposition,
$\bigcirc$ is the next-sample operator, and
$\Box_{[a,b]}$ and $\Diamond_{[a,b]}$ denote
the bounded-always and bounded-eventually operators,
respectively.

The temporal intervals are expressed in physical time.
At sample $t_k$, $\Box_{[a,b]}\phi$ requires $\phi$
to hold at every recorded sample $t_j$ satisfying
$t_j-t_k\in[a,b]$, whereas
$\Diamond_{[a,b]}\phi$ requires satisfaction at
at least one such sample. Verification is restricted
to intervals for which sufficient observations are
available.

\paragraph{Coverage acquisition.}

For each follower $i\in\mathcal F$, define
the atomic propositions
\begin{equation}
\begin{aligned}
\pi_i^p(t_k)
&\Longleftrightarrow
\|r_i(t_k)-p_i\|_2\leq\epsilon_p,\\
\pi_i^v(t_k)
&\Longleftrightarrow
\|\widehat{\dot r}_i(t_k)\|_2\leq\epsilon_v,
\end{aligned}
\label{eq:coverage_acquisition_predicates}
\end{equation}
where $p_i$ is the recursively determined equilibrium
position, $\widehat{\dot r}_i$ is the estimated horizontal
velocity, and $\epsilon_p,\epsilon_v>0$ are the prescribed
position and velocity tolerances.

\paragraph{Geometric feasibility.}

The local centroid and barycentric-weight calculations
require nondegenerate observation cells and nonempty
target subsets. Accordingly, define
\begin{equation}
\begin{aligned}
\pi_i^{\mathrm{cell}}(t_k)
&\Longleftrightarrow
|\mathcal D_i(t_k)|\geq 1,\\
\pi_i^{\mathrm{geo}}(t_k)
&\Longleftrightarrow
|\det A_i(r(t_k))|\geq\delta_A,
\end{aligned}
\label{eq:coverage_geometry_predicates}
\end{equation}
where $\delta_A>0$ is a prescribed nondegeneracy
margin.

Let $\pi^{\mathrm{act}}$ indicate that the coverage
or hold phase is active. The geometric feasibility
specification is
\begin{equation}
\phi_{\mathrm{geo}}
=
\Box_{[0,T]}
\left[
\pi^{\mathrm{act}}\rightarrow
\bigwedge_{i\in\mathcal F}
\left(
\pi_i^{\mathrm{cell}}
\land
\pi_i^{\mathrm{geo}}
\right)
\right].
\label{eq:coverage_geometry_ltl}
\end{equation}

\paragraph{Communication-weight feasibility.}

The barycentric weights must remain nonnegative
and satisfy the unit-sum condition. Define
\begin{equation}
\pi_i^w(t_k)
\Longleftrightarrow
\left(
w_{ij}(t_k)\geq0,\;
\forall j\in\mathcal N_i
\right)
\land
\left(
\sum_{j\in\mathcal N_i}w_{ij}(t_k)=1
\right).
\label{eq:coverage_weight_predicate}
\end{equation}

The associated specification is
\begin{equation}
\phi_w
=
\Box_{[0,T]}
\left[
\pi^{\mathrm{act}}\rightarrow
\bigwedge_{i\in\mathcal F}\pi_i^w
\right].
\label{eq:coverage_weight_ltl}
\end{equation}
In numerical verification, the unit-sum condition
is evaluated using a prescribed numerical tolerance
consistent with the precision of the recorded weights.

\paragraph{Intervehicle separation}

Let $d_s>0$ denote the prescribed minimum horizontal
separation between physical followers. Define
\begin{equation}
\pi_{ij}^{s}(t_k)
\Longleftrightarrow
\|r_i(t_k)-r_j(t_k)\|_2\geq d_s,
\quad i,j\in\mathcal F,\quad i<j.
\label{eq:coverage_safety_predicate}
\end{equation}

The active-flight separation requirement is
\begin{equation}
\phi_{\mathrm{safe}}
=
\Box_{[0,T]}
\left[
\pi^{\mathrm{act}}\rightarrow
\bigwedge_{\substack{i,j\in\mathcal F\\i<j}}
\pi_{ij}^{s}
\right].
\label{eq:coverage_safety_ltl}
\end{equation}

Virtual leaders are excluded from this requirement
because they do not represent physical aircraft.

\paragraph{Bounded-time acquisition with dwell.}

Define the collective acquisition proposition
\begin{equation}
\pi_{\mathrm{acq}}
=
\pi^{\mathrm{act}}\land
\bigwedge_{i\in\mathcal F}
\left(
\pi_i^p\land
\pi_i^v\land
\pi_i^{\mathrm{cell}}
\right).
\label{eq:coverage_collective_acquisition}
\end{equation}

Let $T_a$ denote the maximum acquisition duration
and $T_d$ denote the required uninterrupted dwell
duration. Successful acquisition is specified by
\begin{equation}
\phi_{\mathrm{acq}}
=
\Diamond_{[0,T_a-T_d]}
\Box_{[0,T_d]}\pi_{\mathrm{acq}}.
\label{eq:coverage_acquisition_ltl}
\end{equation}

Thus, an instantaneous threshold crossing is
insufficient to establish successful acquisition.

\paragraph{Sustained coverage.}

Let $T_h$ denote the required hold duration.
Define $\pi^{\mathrm{hold}}$ as the proposition
that the mission supervisor is executing the hold phase.
The post-acquisition station-keeping requirement is
\begin{equation}
\phi_{\mathrm{hold}}
=
\Box_{[0,T]}
\left(
\pi^{\mathrm{hold}}
\rightarrow\pi_{\mathrm{acq}}
\right).
\label{eq:coverage_hold_ltl}
\end{equation}

In addition, the desired acquisition-and-hold
behavior is expressed as
\begin{equation}
\phi_{\mathrm{ah}}
=
\Diamond_{[0,T_a-T_d]}
\Box_{[0,T_d+T_h]}\pi_{\mathrm{acq}}.
\label{eq:coverage_acquisition_hold_ltl}
\end{equation}

The latter specification requires uninterrupted
satisfaction of the acquisition criteria over both
the dwell interval and the subsequent hold duration.

\paragraph{Overall mission specification.}

With $T=T_a+T_h$, the desired active-flight
mission is specified by
\begin{equation}
\boxed{
\phi=
\phi_{\mathrm{geo}}
\land\phi_w
\land\phi_{\mathrm{safe}}
\land\phi_{\mathrm{acq}}
\land\phi_{\mathrm{hold}}
\land\phi_{\mathrm{ah}}.
}
\label{eq:coverage_overall_ltl}
\end{equation}

\begin{remark}
The temporal-logic requirements distinguish
bounded-time acquisition from sustained coverage
and geometric safety. Satisfaction over a sampled
flight record does not, by itself, certify
continuous-time satisfaction between consecutive
observations. The specification also does not
imply satisfaction for other initial conditions,
target distributions, or unmodeled disturbances.
\end{remark}

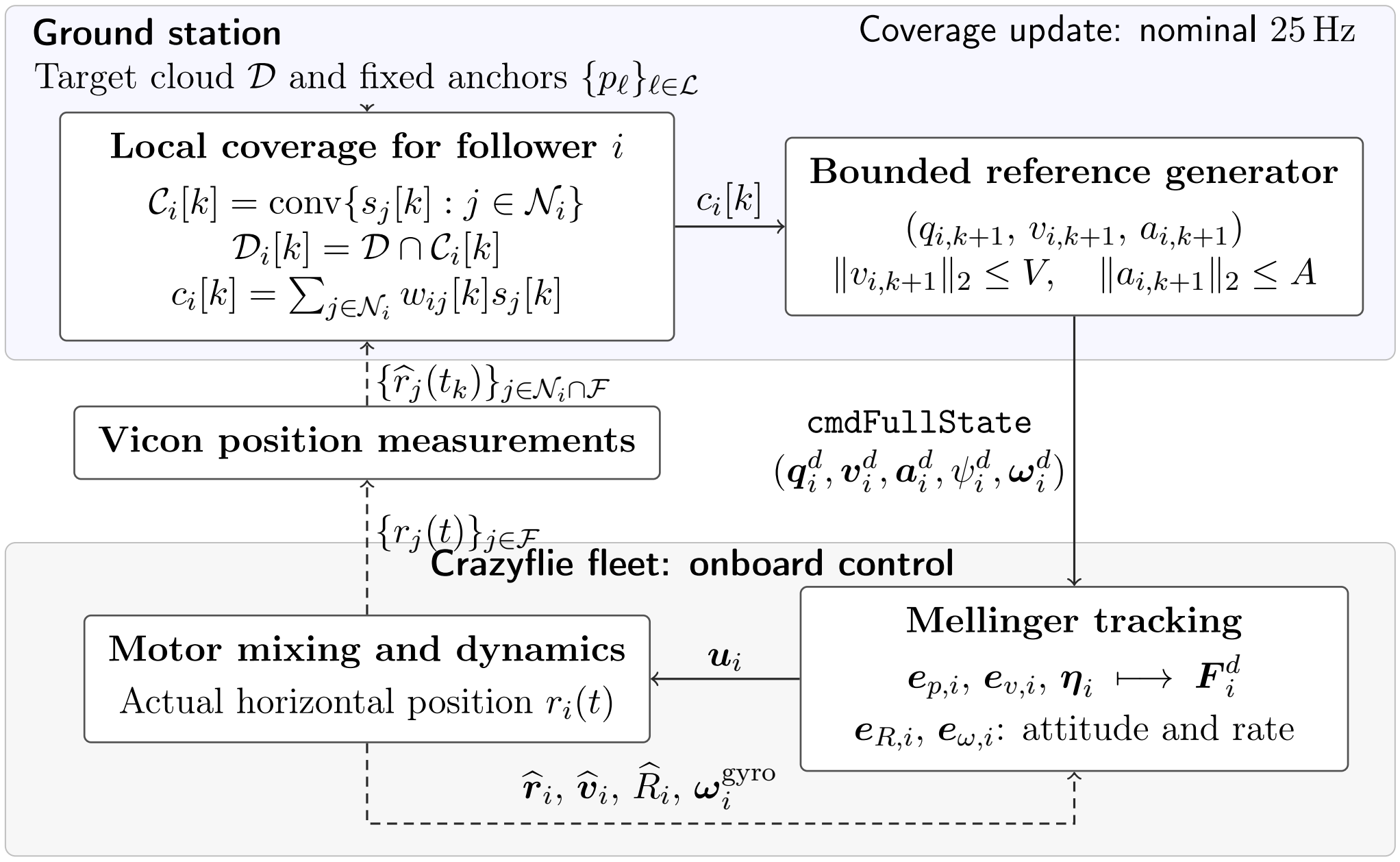
\begin{figure}[!h]
\centering
\resizebox{0.98\linewidth}{!}{%
\begin{tikzpicture}[
  x=1cm,y=1cm,
  font=\small,
  block/.style={draw=black!68,fill=white,rounded corners=2pt,
    line width=.55pt,align=center,inner xsep=7pt,inner ysep=6pt},
    flow/.style={->,line width=.65pt,
    draw=black!84},
  feedback/.style={flow,densely dashed},
  signal/.style={font=\small,inner sep=2pt,align=center},
  region/.style={font=\small\bfseries\sffamily,anchor=west,inner sep=0pt}
]
\filldraw[fill=blue!3,draw=black!25,rounded corners=3pt]
  (0,0.85) rectangle (14.6,4.57);
\filldraw[fill=black!3,draw=black!25,rounded corners=3pt]
  (0,-4.36) rectangle (14.6,-1.07);
\node[region] at (0.27,4.30) {Ground station};
\node[font=\small\sffamily,anchor=east] at (14.34,4.30)
  {Coverage update: nominal $25\,\mathrm{Hz}$};
\node[region] at (4.45,-1.31) {Crazyflie fleet: onboard control};

\node[signal] (inputs) at (3.80,3.80)
  {Target cloud $\mathcal D$ and fixed anchors $\{p_\ell\}_{\ell\in\mathcal L}$};
\node[block,minimum width=6.45cm] (coverage) at (3.80,2.25) {%
  \textbf{Local coverage for follower $i$}\\[3pt]
  $\mathcal C_i[k]=\operatorname{conv}\{s_j[k]:j\in\mathcal N_i\}$\\
  $\mathcal D_i[k]=\mathcal D\cap\mathcal C_i[k]$\\
  $c_i[k]=\sum_{j\in\mathcal N_i}w_{ij}[k]s_j[k]$};
\node[block,minimum width=5.3cm] (shaper) at (11.23,2.25) {%
  \textbf{Bounded reference generator}\\[3pt]
  $(q_{i,k+1},\,v_{i,k+1},\,a_{i,k+1})$\\
  $\|v_{i,k+1}\|_2\le V,\quad\|a_{i,k+1}\|_2\le A$};
\node[block,minimum width=5.75cm] (tracker) at (11.23,-2.50) {%
  \textbf{Mellinger tracking}\\[3pt]
  $\boldsymbol e_{p,i},\,\boldsymbol e_{v,i},\,\boldsymbol\eta_i
    \;\longmapsto\;\boldsymbol F_i^d$\\[2pt]
  $\boldsymbol e_{R,i},\,\boldsymbol e_{\omega,i}$: attitude and rate};
\node[block,minimum width=4.65cm] (plant) at (3.80,-2.50) {%
  \textbf{Motor mixing and dynamics}\\[2pt]
  Actual horizontal position $r_i(t)$};
\node[block,minimum width=4.25cm] (vicon) at (3.80,-0.02)
  {\textbf{Vicon position measurements}};

\draw[flow] (inputs.south) -- (coverage.north);
\draw[flow] (coverage.east) -- node[signal,above] {$c_i[k]$} (shaper.west);
\draw[flow] (shaper.south) -- node[signal,left] {\texttt{cmdFullState}\\[1pt]
  $(\boldsymbol q_i^d,\boldsymbol v_i^d,\boldsymbol a_i^d,
  \psi_i^d,\boldsymbol\omega_i^d)$} (tracker.north);
\draw[flow] (tracker.west) -- node[signal,above] {$\boldsymbol u_i$} (plant.east);
\draw[feedback] (plant.north) -- node[signal,right,yshift=4pt] {$\{r_j(t)\}_{j\in\mathcal F}$}
  (vicon.south);
\draw[feedback] (vicon.north) -- node[signal,right,yshift=-3pt]
  {$\{\widehat r_j(t_k)\}_{j\in\mathcal N_i\cap\mathcal F}$} (coverage.south);
\draw[feedback] (plant.south) -- (3.80,-4.02) --
  node[signal,above=2pt,pos=.40] {$\widehat{\boldsymbol r}_i,\,\widehat{\boldsymbol v}_i,\,
   \widehat R_i,\,\boldsymbol\omega_i^{\mathrm{gyro}}$}
  (11.23,-4.02) -- (tracker.south);
\end{tikzpicture}%
}
\caption{Coverage and flight control for one representative follower.
The ground station sends full-state references; onboard Mellinger
tracking computes the desired force and attitude and produces the
control channels $\boldsymbol u_i$ for motor mixing. Dashed arrows
distinguish Vicon neighbor feedback from onboard tracking feedback.}
\label{fig:coverage_control_architecture}
\end{figure}

Figure~\ref{fig:coverage_control_architecture} shows how the local
coverage law is implemented in flight. The ground station computes
a centroid for each follower and uses it to update a reference with
speed and acceleration limits. The onboard controller then tracks the
transmitted setpoint. The reference generator is needed because the
centroid can change abruptly when a target point crosses a cell edge.

\subsection{Sampled local reference construction}
\label{sec:coverage_sampled_update}

At coordination instant $t_k$, the available horizontal position of a neighbor is denoted by
\begin{equation}
s_j[k]=
\begin{cases}
p_j, & j\in\mathcal L,\\
\widehat r_j(t_k), & j\in\mathcal F,
\end{cases}
\label{eq:coverage_sampled_neighbor}
\end{equation}
where $\widehat r_j(t_k)$ is the Vicon position available to the ground station. Using these positions in \eqref{eq:cell}--\eqref{eq:weights}
gives the sampled cell $\mathcal C_i[k]$, target subset $\mathcal D_i[k]$,
centroid $c_i[k]$, and weights $w_{ij}[k]$ shown in the figure. The separately computed equilibrium $p_i$ enters
the evaluation and acquisition test; it is not an input to the local coverage update.

The ground station executes the updates for all ten aircraft. Each update reads only the prescribed neighbor positions and the points inside the corresponding observation cell. A second-layer follower therefore responds to a measured first-layer position, even while that first-layer aircraft is still moving. For the
convergence analysis, exact position feedback means
$\widehat r_j(t_k)=r_j(t_k)$.

\subsection{Bounded reference generation}
\label{sec:coverage_reference_shaper}

For one follower, suppress the agent index and let $q_k$ and $v_k$ be the stored horizontal reference position and velocity before update $k$. Let $c_k=c_i[k]$ and $h_k$ be the positive integration step used by the reference generator. The generated position at this update is $q_{k+1}$; thus $q_i(t_k)$ below denotes the outgoing position command, not the pre-update state $q_k$.
For radius $R>0$, define $P_R$ as Euclidean projection onto the
closed ball $\{x:\|x\|_2\le R\}$. With $K=\omega_n^2$,
$\beta=2/\omega_n$, acceleration limit $A$, and speed limit $V$, the critically damped update with norm limits is
\begin{align}
g_k&=P_A\bigl(K(q_k-c_k+\beta v_k)\bigr),\notag\\
v_{k+1}&=P_V(v_k-h_k g_k),\notag\\
q_{k+1}&=q_k+h_k v_{k+1},\notag\\
a_{k+1}&=(v_{k+1}-v_k)/h_k.
\label{eq:reference-advance}
\end{align}
The last expression is used for the acceleration command after
the velocity projection. Since $v_k$ is already in the speed
ball, nonexpansiveness of $P_V$ gives
$\|v_{k+1}-v_k\|_2\le h_k\|g_k\|_2\le h_k A$.
Consequently, the outgoing velocity and acceleration satisfy both limits. The reference position is initialized from the measured horizontal position and the reference velocity from zero
at the start of command streaming.

The shaper uses $\omega_n=2\,\mathrm{rad/s}$,
$V=0.25\,\mathrm{m/s}$, and $A=0.50\,\mathrm{m/s^2}$.
The ground station combines these horizontal components with
the altitude and heading commands, then sends the full-state setpoint through the Crazyswarm2 \texttt{cmdFullState} interface.
Figure~\ref{fig:coverage_control_architecture} separates this
reference update from the onboard tracking loop.

\begin{coverageproposition}
\label{prop:coverage_reference_settling}
Let $\omega_n,A,V>0$ and $\|v_0\|_2\le V$. Suppose the
centroid becomes constant at $c^*$ and
\begin{equation}
0<h_{\min}\le h_k\le h_{\max}<\frac{2}{3\omega_n}.
\label{eq:coverage_step_bound}
\end{equation}
Then the bounded reference update~\eqref{eq:reference-advance}
satisfies $q_k\to c^*$, $v_k\to0$, and $a_k\to0$,
even when either limit is active during the approach.
\end{coverageproposition}

\begin{proof}
After the centroid becomes constant, define
$e_k=q_k-c^*$, $y_k=e_k+\beta v_k$, and
$g(x)=P_A(Kx)$. Consider the nonnegative energy
\[
\mathcal E_k=
\int_0^{\|e_k\|_2}\min\{Ks,A\}\,ds
+\tfrac12\|v_k\|_2^2.
\]
For one update, let $h=h_k$, $\delta=v_{k+1}-v_k$,
$n=v_k-hg(y_k)-v_{k+1}$, and
$b=g(y_k)-g(e_{k+1})$. Convexity of the integral and
the speed-projection identity
$v_{k+1}^Tn=V\|n\|_2$ give
\[
\mathcal E_{k+1}-\mathcal E_k
\le-hb^Tv_{k+1}-V\|n\|_2-\tfrac12\|\delta\|_2^2.
\]
Firm nonexpansiveness of $P_A$ and completing the square give
\[
(\beta-h)b^Tv_{k+1}
\ge\frac{\|b\|_2^2}{K}+\beta b^T\delta
\ge-\frac{K\beta^2}{4}\|\delta\|_2^2.
\]
Hence
\[
\mathcal E_{k+1}-\mathcal E_k
\le-\left(\frac12-\frac{hK\beta^2}{4(\beta-h)}\right)
\|\delta\|_2^2-V\|n\|_2.
\]
The step bound makes the coefficient uniformly positive,
so summation yields $\delta,n\to0$. Since $h_k\ge h_{\min}>0$,
\[
a_{k+1}=\delta/h_k\to0,\qquad
g(y_k)=-(\delta+n)/h_k\to0.
\]
Thus $y_k\to0$. Finally,
$y_{k+1}-y_k=h_kv_{k+1}+\beta\delta$ gives $v_k\to0$,
and $e_k=y_k-\beta v_k\to0$.
\end{proof}

\paragraph{Remark.}
The energy coefficient in the proof is positive when
$h_k<2\beta/(2+K\beta^2)$. Substituting
$K=\omega_n^2$ and $\beta=2/\omega_n$ gives
\[
\frac{2\beta}{2+K\beta^2}
=\frac{4/\omega_n}{2+4}
=\frac{2}{3\omega_n}.
\]
For $\omega_n=2\,\mathrm{rad/s}$, this sufficient upper bound
is $1/3\,\mathrm{s}$. The implemented integration range
$[0.001,0.100]\,\mathrm{s}$ satisfies
\eqref{eq:coverage_step_bound}. The proposition establishes
settling of the generated command; aircraft tracking remains
a separate assumption.

\subsection{Augmented Reference Control System}
\label{sec:augmented_reference_control}

To connect the learning-based coverage mechanism
with the formal mission specifications, we introduce
an augmented planning-level control system.
The purpose of this system is to regulate the
reference trajectories supplied to the onboard
flight controllers, rather than directly control
the individual rotor speeds.

For each follower $i\in\mathcal F$, define the
augmented reference state
\begin{equation}
X_i[k]=
\begin{bmatrix}
q_{i,k}\\
v_{i,k}
\end{bmatrix}
\in\mathbb R^4,
\label{eq:coverage_augmented_state}
\end{equation}
where $q_{i,k},v_{i,k}\in\mathbb R^2$
denote the stored horizontal reference position
and velocity before update $k$.

Let
\begin{equation}
u_i[k]\in\mathbb R^2
\label{eq:coverage_planning_action}
\end{equation}
denote the horizontal reference acceleration
selected at the planning level.

Consistent with the semi-implicit integration
scheme in \eqref{eq:reference-advance}, the
augmented reference dynamics are
\begin{equation}
\begin{aligned}
v_{i,k+1}
&=v_{i,k}+h_k u_i[k],\\
q_{i,k+1}
&=q_{i,k}+h_k v_{i,k+1}.
\end{aligned}
\label{eq:coverage_augmented_dynamics}
\end{equation}

Equivalently,
\begin{equation}
X_i[k+1]
=
\mathsf A_kX_i[k]+\mathsf B_ku_i[k],
\label{eq:coverage_augmented_linear_system}
\end{equation}
where
\begin{equation}
\mathsf A_k=
\begin{bmatrix}
I_2&h_kI_2\\
0_{2\times2}&I_2
\end{bmatrix},
\qquad
\mathsf B_k=
\begin{bmatrix}
h_k^2I_2\\
h_kI_2
\end{bmatrix}.
\label{eq:coverage_augmented_matrices}
\end{equation}

The unconstrained nominal coverage action is
defined by
\begin{equation}
u_i^{\mathrm{nom}}[k]
=
-\omega_n^2(q_{i,k}-c_i[k])
-2\omega_nv_{i,k},
\label{eq:coverage_nominal_action}
\end{equation}
where $c_i[k]$ is obtained from the local
target-centroid and barycentric-weight calculations.

The admissible action set is
\begin{equation}
\mathcal U_i(X_i[k])
=
\left\{
u\in\mathbb R^2:
\begin{aligned}
&\|u\|_2\leq A,\\
&\|v_{i,k}+h_ku\|_2\leq V
\end{aligned}
\right\}.
\label{eq:coverage_admissible_actions}
\end{equation}

Consequently, any action selected from
$\mathcal U_i(X_i[k])$ preserves the prescribed
reference velocity and acceleration limits.

\paragraph{Connection to the implemented reference generator.}

The saturated reference update implemented
in the physical experiment corresponds to
the planning action
\begin{equation}
u_i^{\mathrm{base}}[k]
=
\frac{
P_V\left(
v_{i,k}+h_kP_A(u_i^{\mathrm{nom}}[k])
\right)-v_{i,k}
}{h_k}.
\label{eq:coverage_baseline_action}
\end{equation}

By nonexpansiveness of the Euclidean projection,
$u_i^{\mathrm{base}}[k]$ belongs to
$\mathcal U_i(X_i[k])$ whenever
$\|v_{i,k}\|_2\leq V$.

Therefore, the implemented learning-based
reference generator can be interpreted as
an admissible planning policy for
\eqref{eq:coverage_augmented_linear_system}. The augmented reference model provides a foundation
for future specification-driven control synthesis.


\subsection{Onboard Mellinger tracking}
\label{sec:coverage_mellinger_tracking}

The ground station sends the three-dimensional position, velocity, and
acceleration references $(\boldsymbol q_i^d,\boldsymbol v_i^d,
\boldsymbol a_i^d)$ together with desired yaw $\psi_i^d$ and body-rate
reference $\boldsymbol\omega_i^d$. The flight script passes these as
\texttt{ctx['ref']}, \texttt{ctx['ref\_v']}, \texttt{ctx['ref\_a']},
\texttt{0.0}, and \texttt{np.zeros(3)} for each follower. The position
command uses $q_{z,i}^d=0.75\,\mathrm{m}$; the vertical velocity and
acceleration commands are zero. The onboard loop uses the estimated
position $\widehat{\boldsymbol r}_i$, velocity
$\widehat{\boldsymbol v}_i$, and attitude
$\widehat R_i$, along with the gyroscope measurement
$\boldsymbol\omega_i^{\mathrm{gyro}}$.

In the position-control branch of the public Crazyflie implementation
\cite{bitcrazemellingersource}, the errors are
\begin{equation}
\boldsymbol e_{p,i}=\boldsymbol q_i^d-\widehat{\boldsymbol r}_i,
\qquad
\boldsymbol e_{v,i}=\boldsymbol v_i^d-\widehat{\boldsymbol v}_i.
\label{eq:mellinger_translational_errors}
\end{equation}
The firmware names these vectors \texttt{r\_error} and
\texttt{v\_error}, respectively. At each onboard update it accumulates
the position error over the onboard time step and clamps each component
of the resulting integral $\boldsymbol\eta_i$ (\texttt{i\_error\_x},
\texttt{i\_error\_y}, and \texttt{i\_error\_z}). The desired force vector (\texttt{target\_thrust}) is
\begin{equation}
\boldsymbol F_i^d =
m_i(\boldsymbol a_i^d+g\boldsymbol e_3)
+K_p\boldsymbol e_{p,i}
+K_d\boldsymbol e_{v,i}
+K_I\boldsymbol\eta_i,
\label{eq:mellinger_force}
\end{equation}
where $\boldsymbol e_3=(0,0,1)^T$, $g$ is gravitational acceleration,
and $m_i$ is the mass parameter used by the firmware (\texttt{mass}).
Each gain matrix has the form
$K_s=\operatorname{diag}(k_{s,xy},k_{s,xy},k_{s,z})$ for
$s\in\{p,d,I\}$. The corresponding \texttt{ctrlMel} parameter pairs
are \texttt{kp\_xy}/\texttt{kp\_z},
\texttt{kd\_xy}/\texttt{kd\_z}, and
\texttt{ki\_xy}/\texttt{ki\_z}.

The direction of $\boldsymbol F_i^d$ specifies the desired body
$z$-axis; the yaw reference completes the desired attitude.
The collective-thrust command is obtained by projecting the desired
force onto the current body $z$-axis and applying the firmware scale
\texttt{massThrust}. The attitude and body-rate errors
$\boldsymbol e_{R,i}$ and $\boldsymbol e_{\omega,i}$
(\texttt{eR} and \texttt{ew}) enter the moment calculation along
with the attitude integral and the roll and pitch rate-error
derivative terms. The output $\boldsymbol u_i$ groups the firmware
thrust, roll, pitch, and yaw channels sent to motor mixing. These
channels are controller outputs, not measured forces or moments.

The flight configuration selected the onboard Mellinger controller, and the ground station supplied its reference commands. The control law and gain names above describe the public Crazyflie firmware
implementation~\cite{bitcrazemellingersource}; the flight record does not establish the exact firmware revision or numerical gains used. The convergence theorem below assumes that the horizontal position tracking error tends to zero when the position command settles and the commanded velocity and acceleration vanish.

\subsection{Convergence to the desired coverage configuration}
\label{sec:convergence_scope}

The remaining question is whether the online centroids settle to
the particular positions in \eqref{eq:equilibrium}. We adapt
the layer-by-layer argument of~\cite{rastgoftar2025coverage}
to the finite target cloud and the sampled reference update.
We consider ideal continuation of coverage, with $t_k\to\infty$
and without switching to landing or an abort mode.

\begin{coverageassumption}
\label{ass:coverage_geometric_regularity}
The target set is fixed and finite. The online and equilibrium
neighbor triangles are nondegenerate and their target subsets
are nonempty. The analysis uses exact sampled horizontal
positions. No target point lies on the boundary of an
equilibrium observation cell:
\begin{equation}
\mathcal D\cap\partial\overline{\mathcal C}_i=\varnothing,
\qquad i\in\mathcal F.
\label{eq:convergence_boundary_regularity}
\end{equation}
\end{coverageassumption}

\begin{coverageassumption}
\label{ass:coverage_settling_tracking}
If a follower's streamed horizontal position converges to a
constant and its commanded velocity and acceleration converge
to zero, the aircraft tracks the position command asymptotically:
\begin{equation}
\|r_i(t_k)-q_i(t_k)\|_2\to0.
\label{eq:convergence_tracking_assumption}
\end{equation}
This is a property required of the onboard tracking loop under
the ideal operating conditions of the theorem.
\end{coverageassumption}

\begin{coveragetheorem}
\label{thm:coverage_convergence}
Suppose Assumptions~\ref{ass:coverage_graph}--%
\ref{ass:coverage_settling_tracking} hold and the reference update
\eqref{eq:reference-advance} satisfies \eqref{eq:coverage_step_bound}.
Then for every follower $i\in\mathcal F$,
\begin{equation}
r_i(t_k)\to p_i,\qquad q_i(t_k)\to p_i,\qquad
w_i(t_k)\to\overline w_i.
\label{eq:coverage_convergence_limits}
\end{equation}
\end{coveragetheorem}

\begin{proof}
For $i\in\mathcal F_1$, all three neighbors are stationary
virtual leaders. Its cell and target subset therefore equal
their equilibrium counterparts at every update, and
$c_i(t_k)=p_i$. Proposition~\ref{prop:coverage_reference_settling}
gives $q_i(t_k)\to p_i$ and vanishing velocity and acceleration
commands. Assumption~\ref{ass:coverage_settling_tracking}
then gives $r_i(t_k)\to p_i$, by the identity
\begin{equation}
r_i(t_k)-p_i=
\bigl(r_i(t_k)-q_i(t_k)\bigr)+\bigl(q_i(t_k)-p_i\bigr).
\label{eq:convergence_error_decomposition}
\end{equation}

For $i\in\mathcal F_2$, each neighbor is either a fixed
anchor or a convergent first-layer follower. Hence
$A_i(r(t_k))\to A_i(p)$, with $A_i(p)$ invertible. For any
$d\in\mathcal D$, its barycentric coordinates in the online
triangle are $A_i(r(t_k))^{-1}[d^T\;1]^T$. These converge to
its coordinates in the equilibrium triangle. A point belongs
to a closed triangle exactly when its smallest barycentric
coordinate is nonnegative. By \eqref{eq:convergence_boundary_regularity},
the limiting smallest coordinate is strictly positive for
interior points and strictly negative for exterior points.
Its sign therefore agrees with its limiting sign after a
finite index. As $\mathcal D$ is finite, there is a common
index $K_i$ for this cell such that
\begin{equation}
\mathcal D_i(t_k)=\overline{\mathcal D}_i,
\qquad k\ge K_i.
\label{eq:convergence_eventual_membership}
\end{equation}
Thus $c_i(t_k)=p_i$ eventually. Applying the same shaper and
tracking argument as in the first layer gives $q_i(t_k)\to p_i$
and $r_i(t_k)\to p_i$. For either layer, continuity of matrix
inversion in \eqref{eq:weights}, together with the centroid
limit, gives $w_i(t_k)\to A_i(p)^{-1}[p_i^T\;1]^T=\overline w_i$.
\end{proof}

\paragraph{Connection to the flight implementation.}
The code clips the integration step to $[0.001,0.100]\,\mathrm{s}$,
which satisfies the theorem's $1/3\,\mathrm{s}$ upper bound.
Across the 919 coverage and hold updates, the steps ranged from
$0.02585$ to $0.08037\,\mathrm{s}$; none was clipped.
At equilibrium, the implemented barycentric cutoff of $-10^{-9}$
and the exact cutoff of zero selected identical target subsets
across all 9{,}000 point--triangle comparisons.
The minimum distance to the implemented cutoff, measured in
dimensionless barycentric coordinates, was $5.17\times10^{-5}$.
Asymptotic onboard tracking remains an assumption.

The boundary condition is a sufficient condition for a discrete
target cloud: convergence of the triangle vertices alone need
not stabilize the membership of points on a limiting edge.
The proof uses exact triangle membership. To retain the exact-geometry equilibrium in \eqref{eq:equilibrium}, the tolerance must leave its target subsets unchanged.

The theorem derives reference settling from the saturated update and assumes asymptotic tracking of that reference. It does not derive stability of the sampled Mellinger controller, estimator, and radio link.

\subsection{Quantities used in flight evaluation}
\label{sec:validation_quantities}

The flight analysis uses sampled Vicon positions and the
corresponding outgoing commands. At a common update, the
equilibrium position error separates into three contributions:
\begin{equation}
r_i-p_i=(r_i-q_i)+(q_i-c_i)+(c_i-p_i).
\label{eq:coverage_flight_error_components}
\end{equation}
The first term measures command tracking, the second the effect
of reference shaping, and the third the difference between the
online and equilibrium centroids. These are vector differences;
their norms are not generally additive.

\begin{coveragedefinition}
\label{def:coverage_evaluation_errors}
At a common sample time $t_k$, define the horizontal equilibrium,
command tracking, and weight errors by
\begin{equation}
\begin{aligned}
e_i^p(t_k)&=\|r_i(t_k)-p_i\|_2,\\
e_i^q(t_k)&=\|r_i(t_k)-q_i(t_k)\|_2,\\
e_i^w(t_k)&=\|w_i(t_k)-\overline w_i\|_\infty.
\end{aligned}
\label{eq:validation_errors}
\end{equation}
For spatial command tracking, define
\begin{equation}
\begin{aligned}
\widetilde r_i(t_k)&=(x_i(t_k),y_i(t_k),z_i(t_k))^T,\\
\widetilde q_i(t_k)&=(q_{x,i}(t_k),q_{y,i}(t_k),q_{z,i}(t_k))^T,
\end{aligned}
\label{eq:spatial_position_vectors}
\end{equation}
and
\begin{equation}
e_i^{q,3D}(t_k)=\|\widetilde r_i(t_k)-\widetilde q_i(t_k)\|_2.
\label{eq:spatial_command_error}
\end{equation}
\end{coveragedefinition}

The command error indicates how closely the aircraft follows the
shaped reference; the equilibrium error indicates how closely it
approaches the intended coverage configuration. For $K_s$ common
samples in a specified phase, the pooled horizontal command
tracking RMS is
\begin{equation}
\operatorname{RMS}_q=
\left[\frac{1}{|\mathcal F|K_s}\sum_{k=1}^{K_s}
\sum_{i\in\mathcal F}\bigl(e_i^q(t_k)\bigr)^2\right]^{1/2}.
\label{eq:pooled_command_rms}
\end{equation}
This statistic gives equal weight to each recorded vehicle sample.
The minimum sampled horizontal separation between physical
followers is
\begin{equation}
d_{\min}(t_k)=\min_{\substack{i,j\in\mathcal F\\ i<j}}
\|r_i(t_k)-r_j(t_k)\|_2,
\label{eq:sampled_minimum_spacing}
\end{equation}
where $i<j$ refers to the fixed follower ordering.

The acquisition test and subsequent hold provide finite-duration
observations of the position, speed, and cell conditions specified
in the experimental setup. Command tracking, approach to the
coverage configuration, and sampled separation are evaluated
separately. An acquisition time is a threshold-and-dwell
measurement; it is not an estimate of the infinite-time limit
in \eqref{eq:coverage_convergence_limits}.

\section{Experimental setup}\label{sec:setup}

The learning-based deep and decentralized coverage framework was experimentally evaluated using ten Crazyflie~2.1 quadrotors in an
indoor laboratory at the University of Arizona. A Vicon motion-capture system provided vehicle-position feedback to a central ground station running Crazyswarm2. The ground station executed the coverage algorithm
at a frequency of $25\,\mathrm{Hz}$, calculating local target centroids,  updating barycentric communication weights, and transmitting shaped full-state references to the onboard flight controllers. Three
boundary vertices and one interior core were implemented as stationary virtual leaders, defining a two-layer coordination graph for the ten
physical followers. A stored cloud of 900 synthetic target points provided the local observations used to evaluate coverage acquisition, reference tracking, and weight adaptation during flight.

\subsection{Agent configuration }

Vehicles \texttt{cf1}--\texttt{cf10} implement followers $Q_1$--$Q_{10}$. Three followers occupy the first layer and seven occupy the second layer. The boundary leaders $B_1,B_2,B_3$ and interior core $C$ are fixed coordinates in software and are excluded from physical tracking and intervehicle-separation statistics. Horizontal positions are expressed in meters in the common laboratory coordinate frame. The boundary is an equilateral triangle with an inradius of $1.55\,\mathrm{m}$ and area $3\sqrt{3}(1.55)^2\simeq12.48\,\mathrm{m}^2$. Its fixed coordinates, rounded to millimeters for presentation, are
\begin{equation}
\begin{aligned}
p_{B_1}&=(1.850,-2.285)^T\,\mathrm{m},
& p_{B_2}&=(1.850,3.085)^T\,\mathrm{m},\\
p_{B_3}&=(-2.800,0.400)^T\,\mathrm{m},
& p_C&=(0.300,0.400)^T\,\mathrm{m}.
\end{aligned}
\end{equation}
Calculations use the recorded coordinate precision rather than the rounded values displayed here.

\begin{table}[!h]
\centering\small
\caption{Physical followers, directed dependencies, first measured ground positions $a_i$, and run-specific equilibrium $p_i$. Coordinates are in meters. The four leaders are virtual.}\label{tab:graph}
\begin{tabular}{@{}cclrrrr@{}}\toprule
Follower & Layer & In-neighbors & $a_x$ & $a_y$ & $p_x$ & $p_y$\\\midrule
Q$_{1}$ & 1 & B1, B2, C & 1.714 & -0.162 & 0.795 & 0.420 \\
Q$_{2}$ & 1 & B2, B3, C & -0.055 & 1.313 & 0.072 & 0.823 \\
Q$_{3}$ & 1 & B3, B1, C & -0.109 & -0.052 & 0.068 & -0.032 \\
Q$_{4}$ & 2 & B2, C, Q1 & 1.622 & 1.829 & 0.678 & 0.738 \\
Q$_{5}$ & 2 & C, B1, Q1 & 1.437 & -1.080 & 0.725 & 0.065 \\
Q$_{6}$ & 2 & B3, C, Q2 & -1.276 & 0.697 & -0.163 & 0.587 \\
Q$_{7}$ & 2 & C, B2, Q2 & 1.016 & 1.867 & 0.392 & 0.898 \\
Q$_{8}$ & 2 & B3, B1, Q3 & -0.910 & -0.265 & -0.028 & -0.236 \\
Q$_{9}$ & 2 & B1, C, Q3 & 0.803 & -0.828 & 0.380 & -0.108 \\
Q$_{10}$ & 2 & C, B3, Q3 & -0.963 & 0.318 & -0.176 & 0.205 \\
\bottomrule
\end{tabular}
\end{table}

Table~\ref{tab:graph} lists the physical followers, their prescribed
neighbors, the first measured ground positions $a_i$, and the
run-specific equilibrium positions $p_i$. The intended graph was
checked against the graph reconstructed from the measured initial
placement before coverage was enabled. Equilibrium positions were computed recursively from the recorded target cloud, leader coordinates, and graph, and checked against the values recorded by the flight node.

\subsection{Decentralized control architecture}
\label{sec:setup_architecture}

The coordination law follows the local centroid and barycentric
weight updates described in the Sections \ref{sec:problem} and \ref{sec:coverage_approach}. At each update, follower $i$
uses the measured positions of its prescribed neighbors to define
its observation triangle. The target points inside this triangle
determine its centroid $c_i(t)$ and the associated weights. Its local
reference is therefore
\begin{equation}
r_{i,d}(t)=c_i(t)
=\sum_{j\in\mathcal N_i}w_{ij}(t)r_j(t),
\qquad i\in\mathcal F.
\label{eq:setup_local_reference}
\end{equation}

For virtual leaders, $r_j(t)=p_j$ is constant. For physical neighbors, $r_j(t)$ is the measured horizontal position. Downstream updates use
these measured positions rather than the neighbors' desired positions. The weights are recalculated as the target subsets and neighbor geometry change.

The information required by each follower is local to its assigned triangle. In this flight, all updates were executed in a single ground-station process that received the vehicle positions and held
the target cloud in memory. The local observations were obtained by selecting the cloud points within each triangle. This implementation preserves the decentralized information dependencies of the coverage law, while using shared localization and centralized computation. It evaluates physical execution of the hierarchy with software-defined
target observations. The adaptive weights are computed geometrically.

\subsection{Feedback control implementation}
\label{sec:setup_feedback}

A reference generator converts each target centroid into position, velocity, and acceleration commands. Its natural-frequency setting is
$\omega_n=2\,\mathrm{rad/s}$, with horizontal speed and acceleration limits of $0.25\,\mathrm{m/s}$ and $0.50\,\mathrm{m/s^2}$. These limits smooth command changes as the local target subset changes. The horizontal references are combined with a fixed altitude and zero yaw and angular-velocity commands, then transmitted through Crazyswarm2's \texttt{cmdFullState} interface.

The archived configuration selects the Kalman estimator and Mellinger controller for onboard tracking
\cite{crazyswarm2,bitcrazecontrollers,bitcrazestate}. Two radio configurations serve five vehicles each. The ground-station coverage loop was configured at a nominal
$25\,\mathrm{Hz}$, corresponding to a $40\,\mathrm{ms}$ period.
This period is small relative to the reference generator's
characteristic time, $1/\omega_n=0.5\,\mathrm{s}$. The implementation
also limits the integration step to $0.100\,\mathrm{s}$, below the
sufficient bound in~\eqref{eq:coverage_step_bound}. Onboard
stabilization operates separately. Recorded tracking errors and
measured update intervals characterize performance at this setting. Vicon supplies position feedback. The flight node divides successive
position differences by the time between their callbacks, then applies
an exponential filter with coefficient $0.2$. This estimate is used in
the acquisition test. Pose freshness measures the time since receipt of
the latest accepted position.

\subsection{Experimental protocol}
\label{sec:setup_protocol}

The flight comprised five phases. Times are relative to the first
logged coverage sample:
\begin{enumerate}
\item \textbf{Ground recording ($-7.5$ to $-5.6\,\mathrm{s}$):}
Vehicle positions and system status were recorded during preflight checks.

\item \textbf{Takeoff and settling ($-5.5$ to $0\,\mathrm{s}$):}
A $3\,\mathrm{s}$ takeoff command was followed by approximately
$2.5\,\mathrm{s}$ of settling.

\item \textbf{Coverage acquisition ($0$ to $29.2\,\mathrm{s}$):}
Local centroids, weights, and references were updated until all
followers met the acquisition criteria.

\item \textbf{Hold ($29.2$ to $39.2\,\mathrm{s}$):}
Coverage updates and acceptance checks continued to assess
station keeping.

\item \textbf{Landing ($39.2$ to $43.7\,\mathrm{s}$):}
Full-state streaming stopped and a $3\,\mathrm{s}$ landing
command was issued. The logged landing phase spanned $4.50\,\mathrm{s}$.
\end{enumerate}

\begin{figure}[!h]
    \centering
    \includegraphics[width=\linewidth]{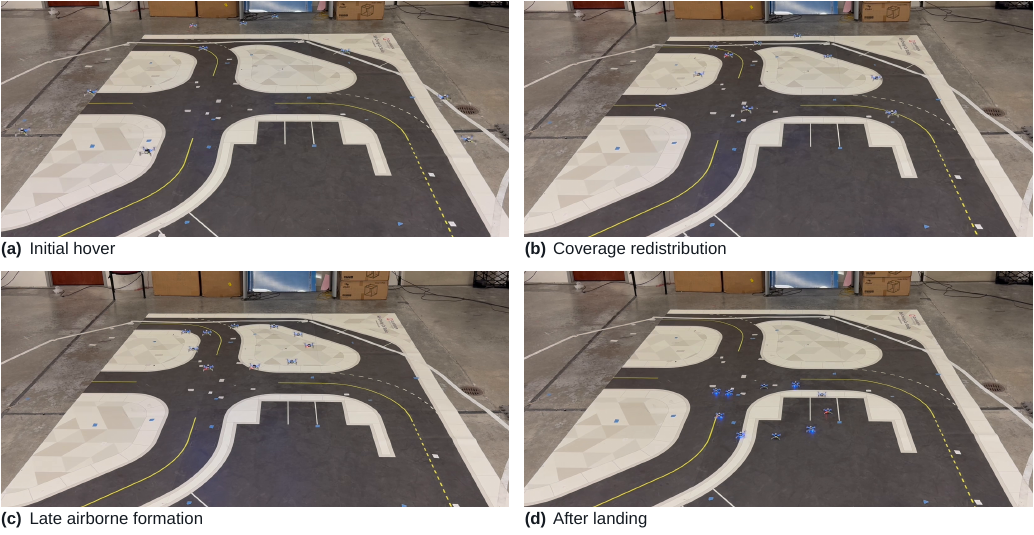}
    \caption{Representative frames from the decentralized learning-based coverage flight experiment:
    (a) initial hover, (b) redistribution during coverage,
    (c) late airborne configuration, and (d) after landing.
    }
    \label{fig:coverage_flight_sequence}
\end{figure}

Figure~\ref{fig:coverage_flight_sequence} shows the quadrotors hovering in their initial dispersed configuration, redistributing during coverage, and forming a more compact arrangement before landing. The final panel shows their positions after landing. The complete experimental flight, including takeoff, coverage acquisition, station keeping, and landing, is available at \href{https://www.youtube.com/watch?v=pXOwh96GMPM}{SMART Laboratory Experimental Flight Video}.

Acquisition was declared when all followers remained within $0.10\,\mathrm{m}$ of their equilibrium positions, had filtered horizontal speeds below $0.10\,\mathrm{m/s}$, and retained nonempty target subsets for at least $1\,\mathrm{s}$. Any failed check reset the timer. These conditions were also monitored during hold. During active flight, violations of spacing, feedback, tracking, or operating limits triggered a landing request. These supervisory checks were disabled before landing and do not guarantee collision avoidance. Table~\ref{tab:parameters} lists the main settings.

\begin{table}[htbp]
\centering
\caption{Main experimental settings.}
\label{tab:parameters}
\small
\begin{tabularx}{\linewidth}
{@{}>{\raggedright\arraybackslash}X
>{\raggedright\arraybackslash}X@{}}
\toprule
Parameter & Value\\
\midrule
Nominal coordination rate & $25\,\mathrm{Hz}$\\
Reference-generator settings &
$\omega_n=2\,\mathrm{rad/s}$; damping ratio $\zeta=1$\\
Command speed limit & $0.25\,\mathrm{m/s}$\\
Command acceleration limit & $0.50\,\mathrm{m/s^2}$\\
Commanded altitude & $0.75\,\mathrm{m}$\\
Acquisition position tolerance & $0.10\,\mathrm{m}$\\
Acquisition speed tolerance & $0.10\,\mathrm{m/s}$\\
Required acquisition dwell & $1\,\mathrm{s}$\\
Maximum coverage duration & $40\,\mathrm{s}$\\
Hold duration & $10\,\mathrm{s}$\\
Landing command duration & $3\,\mathrm{s}$\\
Horizontal spacing threshold & $0.15\,\mathrm{m}$\\
\bottomrule
\end{tabularx}
\end{table}

The analysis distinguishes equilibrium, centroid, and command errors:
\begin{equation}
\begin{aligned}
e_i^p(t)&=\lVert r_i(t)-p_i\rVert_2,\\
e_i^d(t)&=\lVert r_i(t)-c_i(t)\rVert_2,\\
e_i^q(t)&=\lVert r_i(t)-q_i(t)\rVert_2.
\end{aligned}
\label{eq:errors}
\end{equation}
Three-dimensional command error also includes altitude. RMS errors
use all followers and samples within each phase. Separation is
evaluated for all 45 vehicle pairs. Target proximity is measured by
\begin{equation}
J(r)=\frac{1}{900}\sum_{d\in\mathcal D}
\min_{i\in\mathcal F}\lVert d-r_i\rVert_2^2.
\label{eq:pointcost}
\end{equation}
The target-proximity metric $J(r)$ provides a complementary measure of spatial coverage quality by quantifying the mean squared distance from each target point to its nearest follower. Smaller values indicate closer target representation. 
\subsection{Environment and Target Geometry}
\label{sec:setup_environment}

The coverage task used a fixed synthetic cloud of 900 target points inside a disc (Fig.~\ref{fig:formation}) centered at $p_C$. Its area is $20\%$ of the leading triangle's area. Points were generated using uniform angular sampling and square-root radial sampling. Equivalently, the sampling
rule is
\begin{equation}
d_h=
\begin{bmatrix}0.30\\0.40\end{bmatrix}
+R\sqrt{u_h}
\begin{bmatrix}\cos(2\pi v_h)\\\sin(2\pi v_h)\end{bmatrix},
\quad h=1,\ldots,900,
\end{equation}
where $u_h,v_h$ are independent uniform variables on $[0,1]$ and disc radius,
$R=0.891482\,\mathrm{m}$. The compact target within the larger fixed boundary induced inward follower motion as the
network acquired its target-dependent equilibrium. The stored point cloud was used for both the flight
calculations and the subsequent analysis.

\section{Experimental results}\label{sec:results}


The flight completed coverage acquisition, hold, and landing with the recorded outcome \texttt{converged}. The following analysis separates tracking of the transmitted commands from approach to the equilibrium configuration and satisfaction of the stopping criteria. Only the ten physical followers are included. Each contributes 701 coverage and 218 hold records, giving 919 active samples per vehicle. Time is measured from the first coverage sample.

\begin{figure}[!h]
\centering
\includegraphics[width=\linewidth]{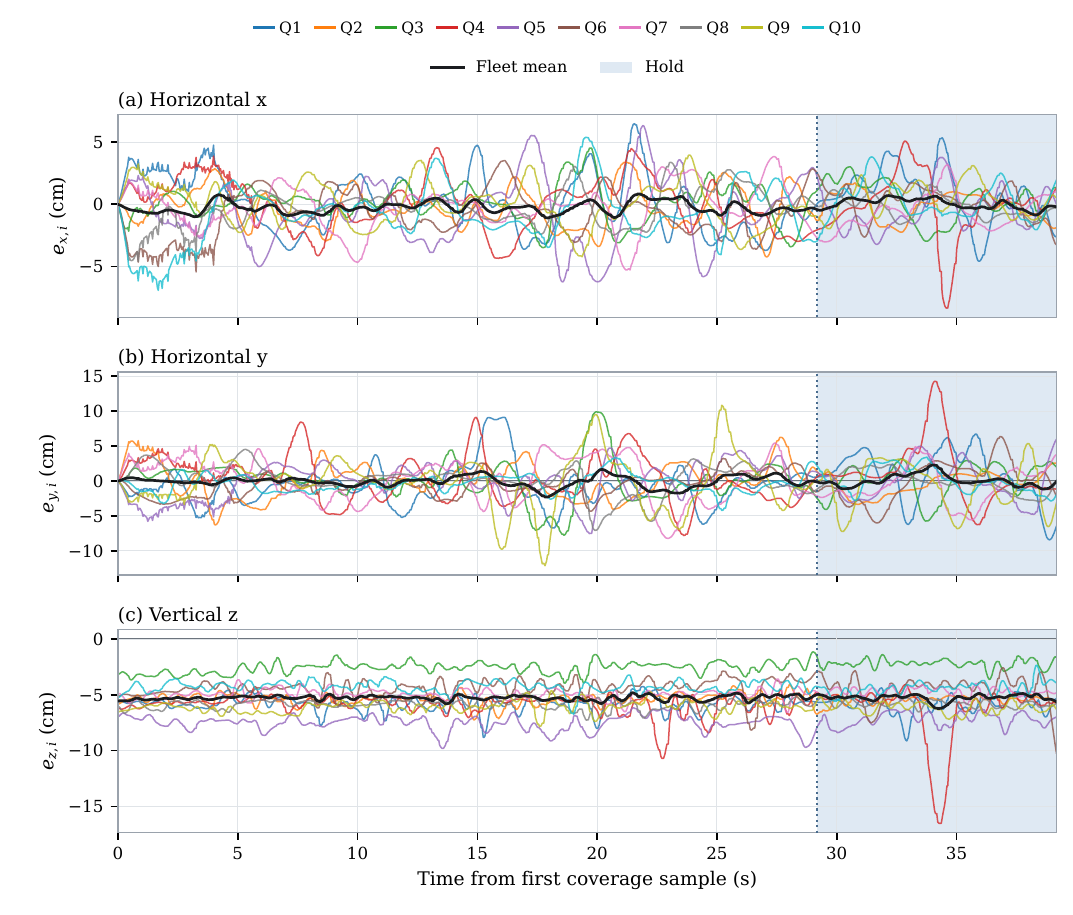}
\caption{Signed position errors relative to the shaped commands for
all ten physical followers: (a) horizontal $x$, (b) horizontal $y$,
and (c) vertical $z$. Black curves show the fleet mean at each sample.
The shaded interval denotes hold; the dotted boundary marks its
start. All logged samples are retained without additional smoothing.}
\label{fig:tracking_error_components}
\end{figure}

Figure~\ref{fig:tracking_error_components} shows the signed tracking
errors throughout coverage and hold. The pooled horizontal command
RMS is $3.34\,\mathrm{cm}$, increasing to $6.41\,\mathrm{cm}$ when
altitude is included. Vertical errors are predominantly negative, with
a pooled mean of $-5.28\,\mathrm{cm}$ relative to the
$0.75\,\mathrm{m}$ altitude command. The difference between the horizontal and spatial RMS values therefore identifies a vertical tracking limitation that would be missed by a planar assessment.

\begin{figure}[!h]
\centering
\includegraphics[width=\linewidth]{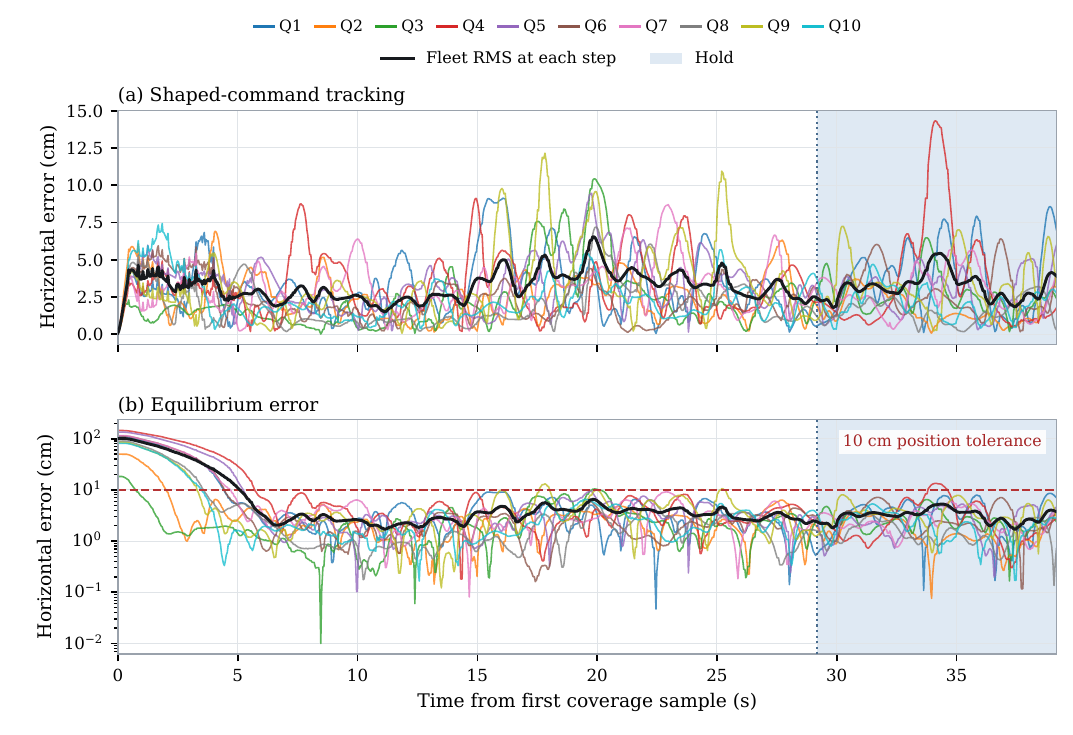}
\caption{Horizontal errors for all ten followers: (a) shaped-command
tracking and (b) equilibrium error on a logarithmic scale. Black
curves show the fleet RMS at each sample. The dashed red line in
(b) marks the $10\,\mathrm{cm}$ equilibrium-position tolerance; it
is not a command-tracking bound. Hold is shaded.}
\label{fig:tracking_error_magnitudes}
\end{figure}

\paragraph{Approach to the coverage equilibrium.}
Figure~\ref{fig:tracking_error_magnitudes} compares horizontal command
tracking with equilibrium error $e_i^p(t)=\lVert r_i(t)-p_i\rVert_2$,
where $r_i=(x_i,y_i)^T$ and $p_i$ is the independently reconstructed
planar equilibrium. During coverage, command-tracking RMS is
$3.33\,\mathrm{cm}$, whereas equilibrium RMS is
$26.40\,\mathrm{cm}$. The latter includes the intended displacement
from the starting formation and should be interpreted as progress
toward coverage, rather than onboard tracking error. During hold,
the corresponding RMS values are $3.36\,\mathrm{cm}$ and
$3.38\,\mathrm{cm}$. These statistics describe distinct errors
during station keeping and should not be interchanged.

\begin{figure}[!h]
\centering
\includegraphics[width=\linewidth]{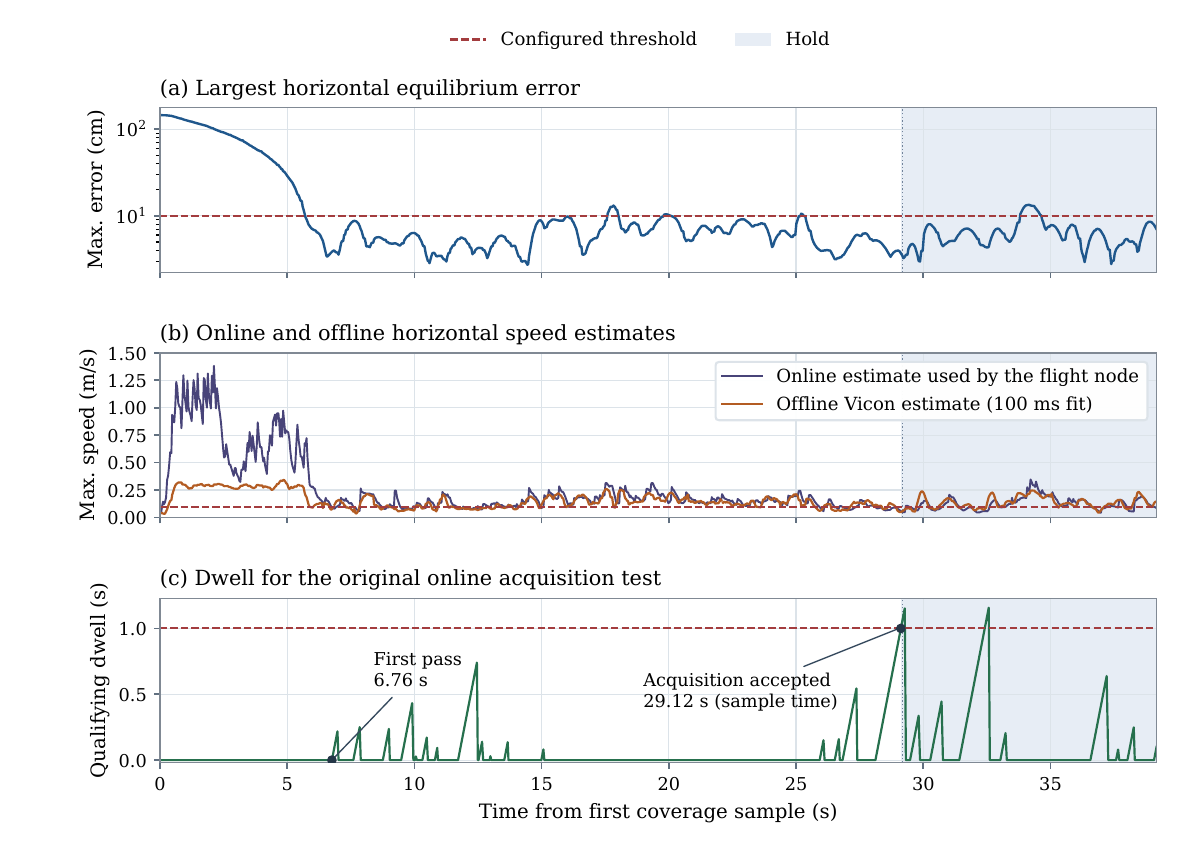}
\caption{Stopping behavior over coverage and hold: (a) largest horizontal
equilibrium error, (b) largest online horizontal speed estimate and an
offline estimate from 100~ms fits to the Vicon positions using bag
timestamps, and (c) elapsed dwell time for the original online test.
The offline estimates were not used in flight. Red dashed lines mark
the configured thresholds, and shading denotes the hold phase.}
\label{fig:tracking_stopping}
\end{figure}

\paragraph{Acquisition and subsequent hold.}
Figure~\ref{fig:tracking_stopping} shows why position error alone does not determine the acquisition time. All instantaneous position, speed, and cell-validity checks first pass at approximately $6.76\,\mathrm{s}$. Subsequent violations reset the dwell timer, and the required uninterrupted one-second interval is completed only
at the final coverage sample, $29.1195\,\mathrm{s}$ after coverage begins. The event-to-event duration is approximately $29.172\,\mathrm{s}$; acquisition is therefore reported as $29.2\,\mathrm{s}$. At the final coverage sample, the maximum equilibrium error is $3.71\,\mathrm{cm}$ and the maximum filtered horizontal speed is $0.0543\,\mathrm{m/s}$. These results establish satisfaction of the acquisition specification $\phi_{\mathrm{acq}}$ but violation of the sustained-hold specification $\phi_{\mathrm{hold}}$. Consequently, the overall mission specification $\phi$ in~\eqref{eq:coverage_overall_ltl} is not fully satisfied.

During the subsequent hold, pooled equilibrium error has a mean of
$2.76\,\mathrm{cm}$ and an RMS of $3.38\,\mathrm{cm}$.
Follower $Q_4$ reaches a maximum of $13.38\,\mathrm{cm}$ and accounts
for all 21 records exceeding the position tolerance. All followers
meet that tolerance at the other 197 of 218 hold records
($90.4\%$). The combined instantaneous position, estimated-speed,
and cell test passes at 80 records ($36.7\%$), principally because
the filtered speed estimates also exceed their threshold. These are
the pose-derived estimates used by the supervisor, rather than
commanded speeds. Successful acquisition therefore precedes
imperfect station keeping in this flight; the completed dwell
interval does not establish persistent satisfaction of the criteria.

\begin{table}[!h]
\centering
\caption{Per-follower errors in centimeters. Hold equilibrium
statistics use 218 samples per vehicle; command-tracking RMS uses
all 919 coverage and hold samples. The pooled row uses all applicable
vehicle--sample pairs, and its maximum is the fleet maximum.}
\label{tab:tracking}
\begingroup
\small
\setlength{\tabcolsep}{4pt}
\begin{tabular}{@{}lrrrrr@{}}
\toprule
&\multicolumn{3}{c}{Hold equilibrium error}
&\multicolumn{2}{c}{Command RMS}\\
\cmidrule(lr){2-4}\cmidrule(l){5-6}
Follower & Mean & RMS & Max. & XY & 3D\\
\midrule
$Q_{1}$ & 3.73 & 4.41 & 8.56 & 3.92 & 7.06 \\
$Q_{2}$ & 1.61 & 1.87 & 3.73 & 2.72 & 6.07 \\
$Q_{3}$ & 2.68 & 2.94 & 6.46 & 3.08 & 4.01 \\
$Q_{4}$ & 3.70 & 5.05 & 13.38 & 4.22 & 7.54 \\
$Q_{5}$ & 2.78 & 3.15 & 5.30 & 3.65 & 8.32 \\
$Q_{6}$ & 2.92 & 3.43 & 7.15 & 2.75 & 5.24 \\
$Q_{7}$ & 2.73 & 3.04 & 5.92 & 3.48 & 6.01 \\
$Q_{8}$ & 1.51 & 1.69 & 3.31 & 2.41 & 6.35 \\
$Q_{9}$ & 3.71 & 4.14 & 8.00 & 3.94 & 7.28 \\
$Q_{10}$ & 2.25 & 2.51 & 5.31 & 2.67 & 5.08 \\
\midrule
Pooled & 2.76 & 3.38 & 13.38 & 3.34 & 6.41 \\
\bottomrule

\end{tabular}
\endgroup
\end{table}

Table~\ref{tab:tracking} reports the vehicle-level statistics.
Hold equilibrium RMS ranges from $1.69\,\mathrm{cm}$ for $Q_8$ to
$5.05\,\mathrm{cm}$ for $Q_4$. This variation shows why the fleet
RMS should be accompanied by individual results. The $Q_4$ excursion
is retained in every plot and statistic. The analysis characterizes
the recorded flight and does not treat its successive samples as
independent experimental trials.
\paragraph{Sensitivity to speed estimation}
The $0.25\,\mathrm{m/s}$ limit applies to commanded horizontal speed.
Replaying the online estimator from the logged Vicon positions and
callback times reproduced the acquisition decision. The pose headers
contained no capture timestamps.
At the $Q_1$ peak ($2.12\,\mathrm{s}$), consecutive poses differed by
$3.08\,\mathrm{mm}$ and were processed $1.81\,\mathrm{ms}$ apart,
although their bag timestamps were $9.72\,\mathrm{ms}$ apart.
A trailing $100\,\mathrm{ms}$ linear fit to the bagged positions gave
$0.30\,\mathrm{m/s}$ for $Q_1$ at that sample, compared with
$1.38\,\mathrm{m/s}$ online. The largest offline estimate in the first
$2.5\,\mathrm{s}$ was $0.32\,\mathrm{m/s}$.

Applying the same acquisition criteria retrospectively to the
$100\,\mathrm{ms}$ estimates yielded a qualifying dwell at
$12.52\,\mathrm{s}$ on the recorded trajectory. This retrospective check quantifies the sensitivity of the acquisition
criterion to velocity estimation. The recorded phase transition remains
$29.2\,\mathrm{s}$.

\paragraph{Ground-station timing}
Across the 919 coverage and hold updates, the logged loop work took
a median of $39.83\,\mathrm{ms}$, with a 95th percentile of
$59.68\,\mathrm{ms}$ and a maximum of $75.94\,\mathrm{ms}$.
This measurement includes callback processing, coverage and reference
calculations, command publication, and preparation of the log records.
The measured intervals between updates (see Section~\ref{sec:convergence_scope}) had a median of
$40.79\,\mathrm{ms}$, with a 95th percentile of $59.22\,\mathrm{ms}$
and a maximum of $80.37\,\mathrm{ms}$. Of these intervals, 507
($55.2\%$) exceeded the nominal $40\,\mathrm{ms}$ period.

\subsection{Formation trajectories and configuration evolution}

\begin{figure}[!h]\centering
\includegraphics[width=.70\linewidth]{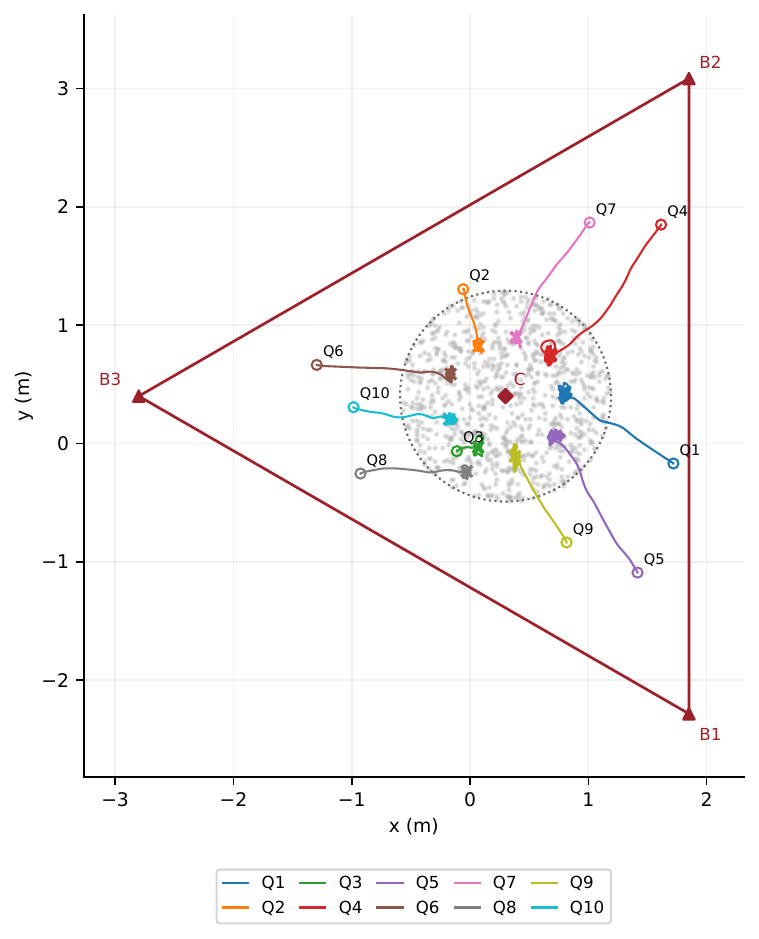}
\caption{Measured physical coverage and hold trajectories. Open circles mark the first coverage sample and crosses mark the reconstructed equilibrium. Red triangles and the red diamond are fixed virtual leaders. Gray points are the synthetic target cloud. Plot limits include all three boundary vertices with a margin; the complete triangle is visible.}\label{fig:formation}
\end{figure}

Figure~\ref{fig:formation} shows the measured active trajectories, initial active positions, and recursive equilibrium markers. The leading triangle and core remain fixed in software. Physical followers move inward from a broad initial configuration toward the target cloud, while preserving their prescribed in-neighbor lists.

\begin{figure}[!h]\centering
\includegraphics[width=\linewidth]{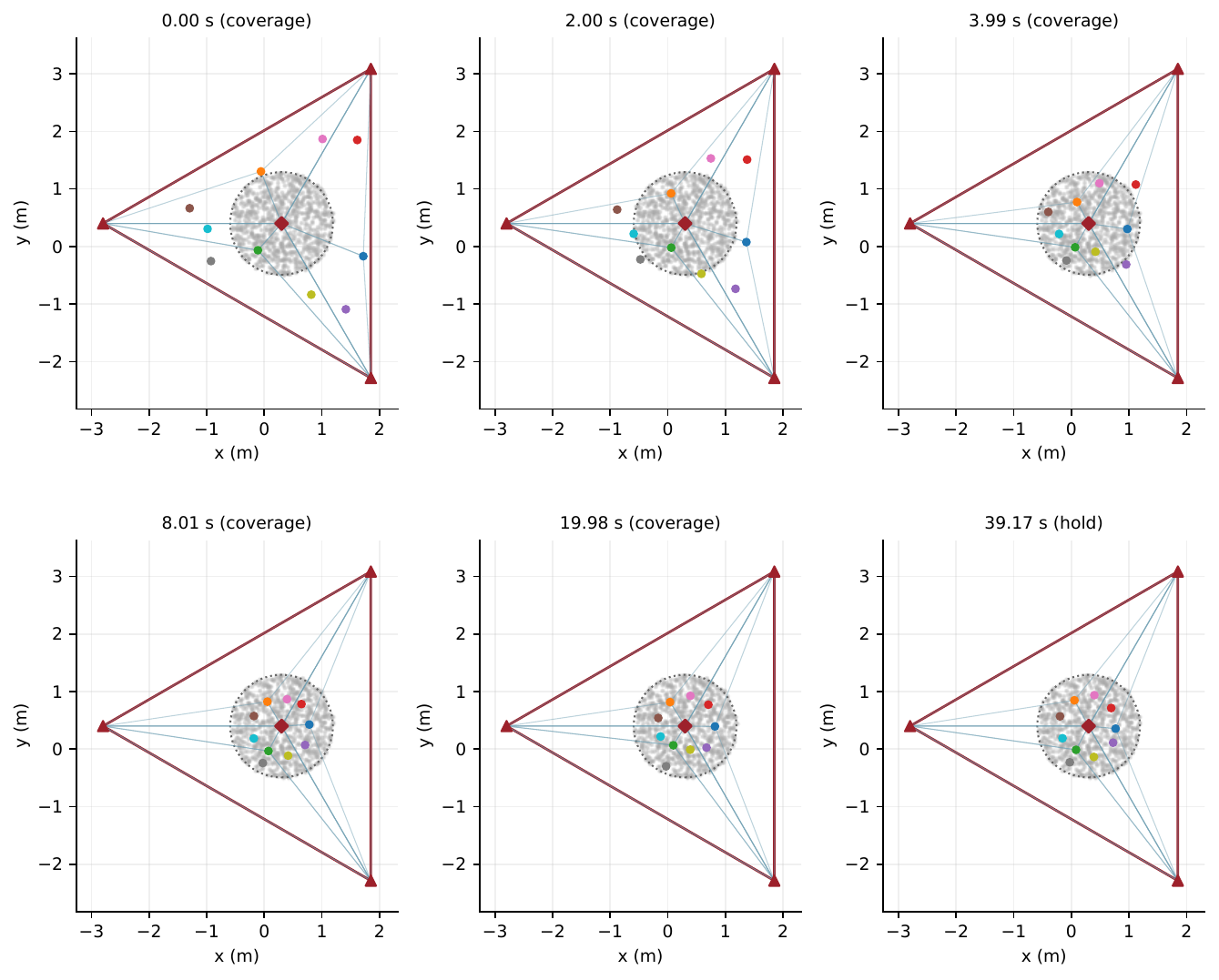}
\caption{Physical formation snapshots reconstructed from common loop records. Light blue lines outline neighbor triangles, colored dots identify the ten followers, and gray dots show target points. The complete boundary and every neighbor triangle are visible in all six panels. Time is relative to the first coverage sample; the last panel lies in hold.}\label{fig:snapshots}
\end{figure}

The snapshots in Fig.~\ref{fig:snapshots} show the geometry at approximately 0, 2, 4, 8, 20, and 39~s from coverage activation. All panels use the same full-triangle viewport. Early motion is dominated by relocation into the target region. Later motion is much smaller in spatial scale but remains visible in the coordinate and error histories. A final snapshot alone would conceal both the transient spacing changes and the hold excursion, so it is interpreted together with the time-resolved plots.

The descriptive target-proximity statistic~\eqref{eq:pointcost} decreases from 0.41035~m$^2$ at the first coverage record to 0.05929~m$^2$ at the last hold record, an approximately 85.6\% reduction. At the recursive equilibrium it is 0.05962~m$^2$.

\subsection{Validation of centroid adaptation and graph consistency}

The measured initial placement induces the recorded graph, including all three first-layer and seven second-layer assignments. The offline equilibrium is independently reconstructed from the target and graph in layer order. No equilibrium correction is fitted to the measured final positions: the reference is obtained from the target geometry before examining the final tracking residuals.

\begin{figure}[!h]\centering
\includegraphics[width=\linewidth]{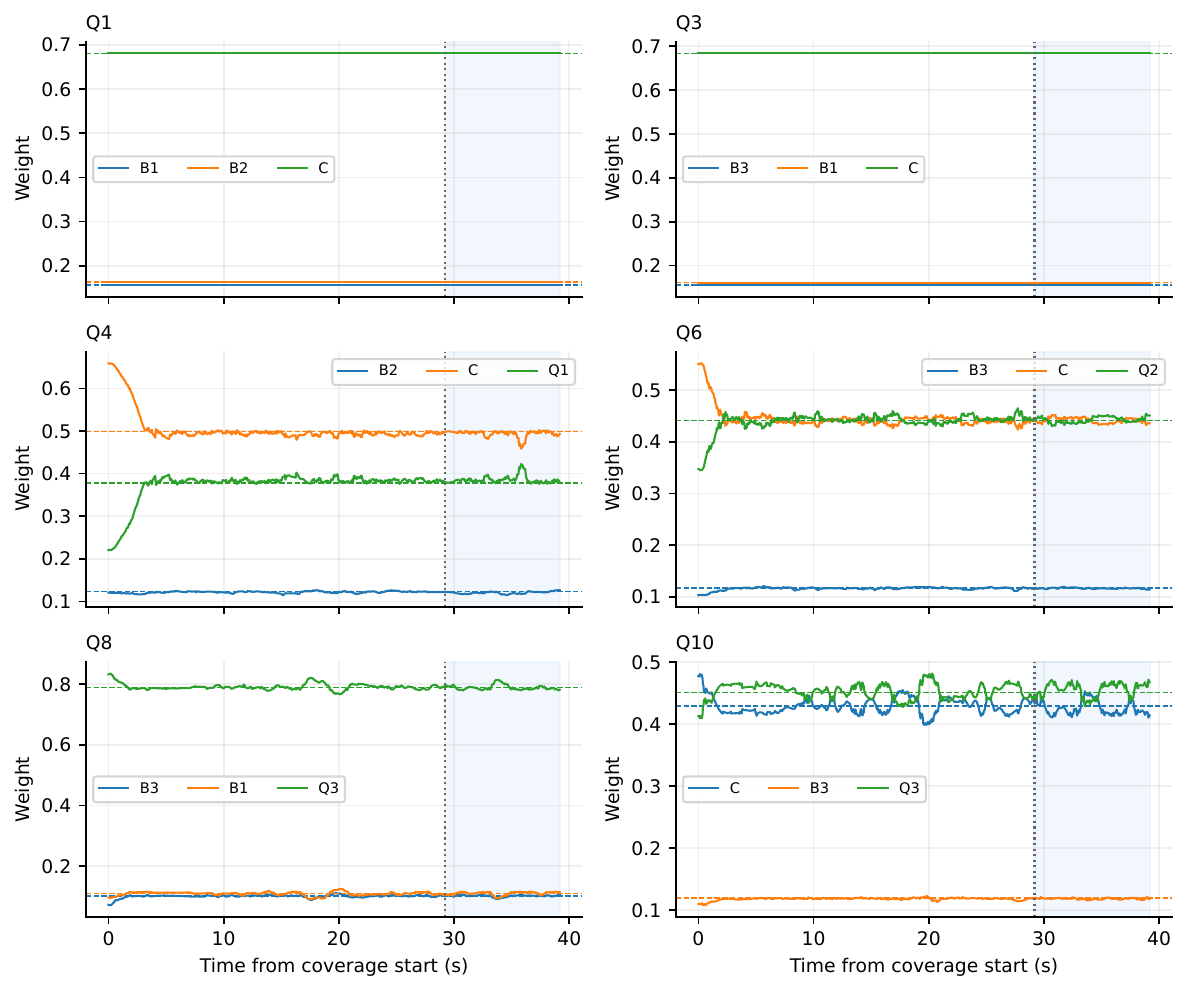}
\caption{Representative adaptive barycentric weights from the physical run. Solid traces are online values; dashed horizontal lines are recursively calculated equilibrium weights. Legends identify the corresponding in-neighbors. The first-layer examples have fixed geometric inputs. Second-layer weights continue varying in hold as measured upstream vertices move.}\label{fig:weights}
\end{figure}

The weight histories in Fig.~\ref{fig:weights} distinguish these layers. First-layer weights are constant at their equilibrium values up to logging precision because their cells use fixed virtual anchors and the target is static. This is an expected geometric property, rather than evidence of measured first-layer station keeping. Second-layer weights vary as their physical neighbor moves and points change cell membership. Maximum absolute weight discrepancy over hold is 0.044762. The record supports approach to and fluctuations around the equilibrium representation, not exact weight convergence at every hold instant.

No active cell is empty. The minimum target count is 50 during coverage and 67 during hold. All logged active weights remain positive, with a minimum of 0.070623. Their sums differ from unity by at most approximately $10^{-6}$, consistent with six-decimal logging. These checks directly support the well-definedness of the evaluated centroid calculation at sampled instants. They do not establish the same properties for a sparser target, a different initial geometry, or unrecorded between-sample motion.

\subsection{Phase-by-phase tracking and sampled separation}

Table~\ref{tab:phases} resolves the mission by the node's phase labels. Ground and takeoff equilibrium errors are approximately one meter because the coverage relocation has not yet been commanded. These values describe the initial task offset, not a failed attempt to track the final formation during takeoff. Command-tracking statistics are reported only where full-state coverage commands are active. Landing uses a different command mode and is retained separately.

\begin{table}[htbp]\centering\small
\caption{Phase-resolved physical-flight summaries. Duration is the span between first and last samples in that phase. Equilibrium mean and command RMS are horizontal and in centimeters; minimum gap is recomputed from the 45 synchronized follower pairs.}\label{tab:phases}
\resizebox{\linewidth}{!}{
\begin{tabular}{@{}lrrrrr@{}}\toprule
Phase & Frames & Span (s) & Eq. mean (cm) & Command RMS (cm) & Min. gap (m)\\\midrule
Ground & 50 & 1.97 & 93.46 & -- & 0.49207 \\
Takeoff & 138 & 5.48 & 94.29 & -- & 0.45167 \\
Coverage & 701 & 29.12 & 10.86 & 3.33 & 0.16667 \\
Hold & 218 & 9.99 & 2.76 & 3.36 & 0.15638 \\
Landing & 176 & 4.50 & 5.21 & -- & 0.15033 \\
\bottomrule
\end{tabular}}
\end{table}

\begin{figure}[!h]\centering
\includegraphics[width=\linewidth]{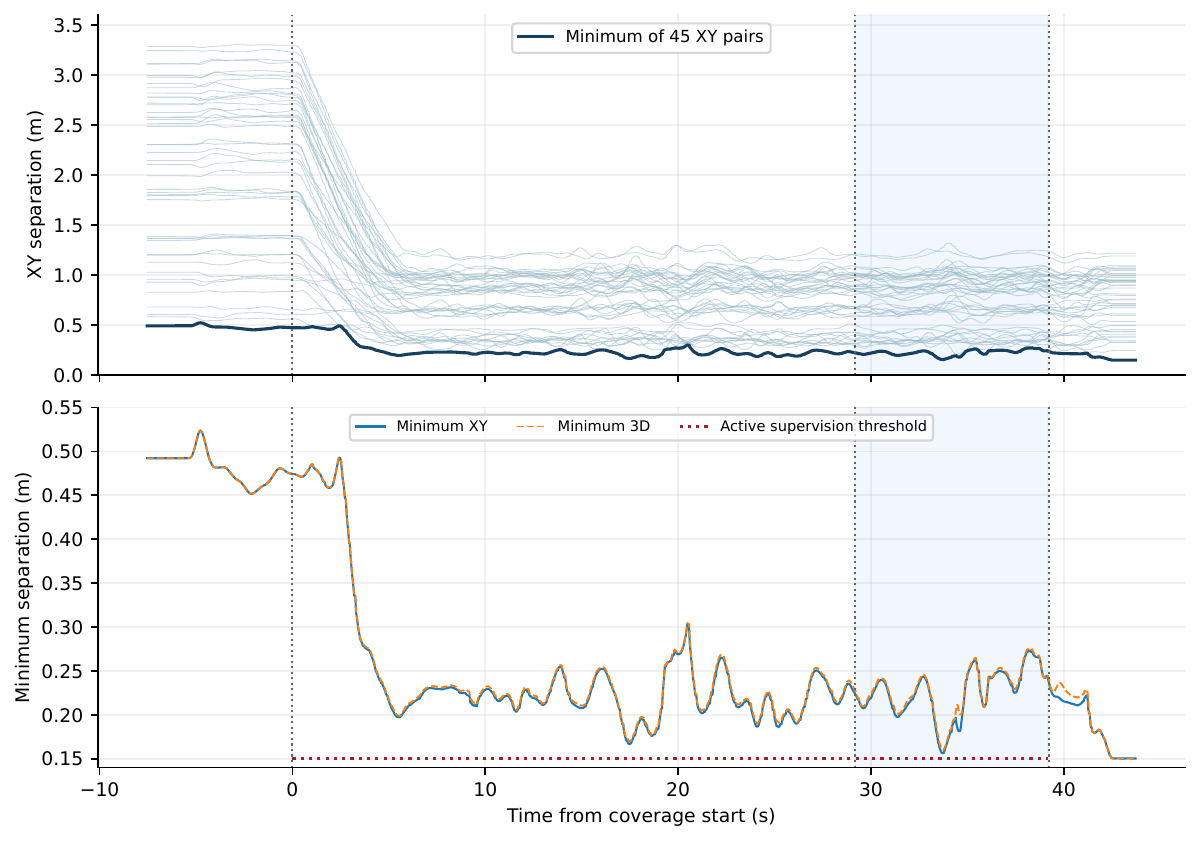}
\caption{Sampled follower spacing from the physical record. Top: all 45 horizontal pairs and their minimum. Bottom: horizontal and three-dimensional minima at the same logged steps. The 0.15~m line is drawn over coverage and hold, when active checks are enabled. Ground, takeoff, and landing lie outside that active interval; their samples remain visible for context.}\label{fig:separation}
\end{figure}

Minimum recomputed horizontal spacing is 0.16667~m during coverage and 0.15638~m during hold, both between $Q_3$ and $Q_8$. The active minimum exceeds the 0.15~m threshold by approximately 6.38~mm. Recomputed three-dimensional minima are 0.16975~m and 0.16021~m, respectively. The horizontal threshold is the one evaluated by the node, so a larger three-dimensional value is not substituted when assessing the supervisor's margin. Figure~\ref{fig:separation} shows all 45 horizontal pair histories and the detailed minimum.

During landing, the minimum horizontal gap falls to 0.15033~m between $Q_1$ and $Q_5$. This value is only approximately 0.33~mm above the nominal active threshold and occurs while active checks are disabled. It should not be described as a safety margin enforced by the coverage supervisor. More generally, the recorded positions, vehicle geometry, motion-capture uncertainty, and command delivery do not provide a continuous-time collision-clearance certificate. The small measured margin makes those missing quantities experimentally consequential rather than a purely formal qualification.

\section{Discussion}\label{sec:discussion}
\subsection{Interpretation of the physical validation}

The experimental flight supports the practical implementation of the local centroid mechanism for the tested target and communication graph. The reconstructed graph and equilibrium agree with the flight records, local cells remain populated, and the weights retain their barycentric
properties. The team also satisfies the prescribed position, speed, and dwell criteria, connecting the geometric calculations to measured vehicle motion.

These results demonstrate finite-time acquisition within the specified tolerances. They do not establish asymptotic convergence or guarantee that the criteria remain satisfied afterward. During the subsequent
$10\,\mathrm{s}$ hold, a position excursion and repeated violations of the estimated-speed threshold indicate that acquisition and sustained
station keeping should be assessed separately. The findings therefore support feasibility under the recorded conditions, while broader
robustness requires additional experiments.

\subsection{Comparison with related approaches}

\begin{table}[!h]
\centering
\small
\caption{Structural comparison of related approaches. The entries describe their mechanisms, rather than measured performance.}
\label{tab:comparison}
\begin{tabularx}{\linewidth}{
@{}>{\raggedright\arraybackslash}p{0.19\linewidth}
*{3}{>{\raggedright\arraybackslash}X}@{}
}
\toprule
Property &
Centroidal coverage~\cite{cortes2004coverage} &
Affine coordination~\cite{mazmanyan2026affine} &
Present experiment\\
\midrule
Spatial organization &
Voronoi regions &
Affine formation &
Layered neighbor triangles\\

Reference generation &
Regional centroids &
Leader-prescribed motion &
Local target centroids\\

Barycentric weights &
Not required &
Fixed &
Updated online\\

Leader role &
Not intrinsic &
Moving leaders &
Four stationary virtual leaders\\

Cell overlap &
Disjoint region interiors &
No target partition &
Overlap across layers permitted\\

Experimental comparison &
No matched baseline &
Separate published experiment &
One ten-vehicle flight\\
\bottomrule
\end{tabularx}
\end{table}

Table~\ref{tab:comparison} compares the information and geometric structures of three coordination approaches. Classical centroidal coverage assigns agents to Voronoi regions, whereas affine coordination propagates leader-prescribed motion through fixed barycentric weights. The present implementation uses a fixed hierarchy of neighbor triangles and updates its weights from local target centroids.

The recorded flight demonstrates feasibility but does not establish superiority over these alternatives. No matched baseline or controlled
comparison of reference generators was included. Consequently, the results do not support claims of faster acquisition, lower energy
consumption, or greater robustness. A meaningful benchmark would require
the same vehicles, motion limits, initial conditions, target data, safety policy, and evaluation metrics. Convergence times from different tasks alone would not provide a reliable performance comparison.

\subsection{Limitations and future experimental work}

The evaluation is limited to one flight with a uniform synthetic target, one random seed, a two-layer graph, and stationary virtual leaders. Moving targets, sensing uncertainty, obstacles, topology
changes, and outdoor disturbances remain untested. Ground-station execution also leaves onboard distributed computation and target
sensing unverified.

Future experiments should first repeat the present configuration to
measure variability and completion rate, then vary target distribution, point count, initial placement, graph depth, and command limits.
Aborts, empty-cell events, and timeouts should be retained. Flight-level outcomes should be reported separately from tracking errors to distinguish reliability from precision.

The observed altitude deficit requires controlled hover and motion tests with documented vehicle mass, battery condition, firmware, and
estimator settings. Subsequent close-proximity tests could help
separate vehicle-specific effects from aerodynamic interactions. Controller modifications should be evaluated in new flights with
recorded software versions and configurations; retrospective
corrections should remain separate from the original results.

\section{Conclusion}
\label{sec:conclusion}

This study demonstrated a physical realization of decentralized learning-based coverage using ten Crazyflie quadrotors and four stationary virtual leaders. Local target-centroid calculations and
adaptive barycentric weights were integrated with motion-capture feedback, reference generation, and onboard tracking. Independent reconstruction confirmed consistency between the target geometry, communication graph, and equilibrium used to evaluate the flight.

The flight supervisor accepted coverage after $29.2\,\mathrm{s}$ using
its online speed estimate. The earlier pass obtained by reprocessing the Vicon positions shows that this acquisition time depends on the
estimator. During hold, the horizontal equilibrium RMS error was $3.38\,\mathrm{cm}$.
All active cells remained populated, and minimum sampled horizontal separation was $15.64\,\mathrm{cm}$. However, a subsequent position excursion and an altitude deficit showed that successful acquisition did not ensure sustained acceptance.

The results support feasibility for the tested configuration.
Repeated flights, physical target sensing, distributed execution, and matched benchmarks are needed to assess reliability and broader
applicability. Separating geometric convergence from command tracking provides a basis for evaluating these extensions.

\bibliographystyle{elsarticle-num}
\bibliography{references}

@article{rastgoftar2025coverage,
 author={Rastgoftar, Hossein},
 title={Deep and Decentralized Multiagent Coverage of a Target With Unknown Distribution},
 journal={IEEE Transactions on Control of Network Systems},year={2025},volume={12},number={2},pages={1393--1405},doi={10.1109/TCNS.2025.3525802}}

@article{mazmanyan2026affine,
  author = {Mazmanyan, Garegin and Rastgoftar, Hossein},
  title = {{Decentralized affine transformation for scalable and safe multi-agent aerial coordination}},
  journal = {Aerospace Science and Technology},
  year = {2027},
  volume = {180},
  pages = {113539},
  doi = {10.1016/j.ast.2026.113539},
}

@article{cortes2004coverage,
  author = {Cort\'{e}s, J. and Mart\'{i}nez, S. and Karata\c{s}, T. and Bullo, F.},
  title = {{Coverage Control for Mobile Sensing Networks}},
  journal = {IEEE Transactions on Robotics and Automation},
  year = {2004},
  volume = {20},
  number = {2},
  pages = {243--255},
  doi = {10.1109/tra.2004.824698},
}

@article{biswal2022density,
  author = {Biswal, Shiba and Elamvazhuthi, Karthik and Berman, Spring},
  title = {{Decentralized Control of Multiagent Systems Using Local Density Feedback}},
  journal = {IEEE Transactions on Automatic Control},
  year = {2022},
  volume = {67},
  number = {8},
  pages = {3920--3932},
  doi = {10.1109/tac.2021.3109520},
}

@inproceedings{preiss2017crazyswarm,
  author = {Preiss, James A. and H\"{o}nig, Wolfgang and Sukhatme, Gaurav S. and Ayanian, Nora},
  title = {{Crazyswarm: A large nano-quadcopter swarm}},
  booktitle = {2017 IEEE International Conference on Robotics and Automation (ICRA)},
  year = {2017},
  pages = {3299--3304},
  doi = {10.1109/icra.2017.7989376},
}

@article{rastgoftar2021affine,
  author = {Rastgoftar, Hossein and Kolmanovsky, Ilya V.},
  title = {{Safe Affine Transformation-Based Guidance of a Large-Scale Multiquadcopter System}},
  journal = {IEEE Transactions on Control of Network Systems},
  year = {2021},
  volume = {8},
  number = {2},
  pages = {640--653},
  doi = {10.1109/tcns.2021.3084038},
}

@article{rastgoftar2022continuum,
  author = {Rastgoftar, Hossein and Atkins, Ella M. and Kolmanovsky, Ilya V.},
  title = {{Scalable Vehicle Team Continuum Deformation Coordination With Eigen Decomposition}},
  journal = {IEEE Transactions on Automatic Control},
  year = {2022},
  volume = {67},
  number = {5},
  pages = {2514--2521},
  doi = {10.1109/tac.2021.3079208},
}

@article{lloyd1982,
  author = {Lloyd, S.},
  title = {{Least squares quantization in PCM}},
  journal = {IEEE Transactions on Information Theory},
  year = {1982},
  volume = {28},
  number = {2},
  pages = {129--137},
  doi = {10.1109/tit.1982.1056489},
}

@article{schwager2009,
  author = {Schwager, Mac and Rus, Daniela and Slotine, Jean-Jacques},
  title = {{Decentralized, Adaptive Coverage Control for Networked Robots}},
  journal = {The International Journal of Robotics Research},
  year = {2009},
  volume = {28},
  number = {3},
  pages = {357--375},
  doi = {10.1177/0278364908100177},
}

@article{cortes2005,
  author = {Cort\'{e}s, Jorge and Mart\'{i}nez, Sonia and Bullo, Francesco},
  title = {{Spatially-distributed coverage optimization and control with limited-range interactions}},
  journal = {ESAIM: Control, Optimisation and Calculus of Variations},
  year = {2005},
  volume = {11},
  number = {4},
  pages = {691--719},
  doi = {10.1051/cocv:2005024},
}

@article{macenski2022,
  author = {Macenski, Steven and Foote, Tully and Gerkey, Brian and Lalancette, Chris and Woodall, William},
  title = {{Robot Operating System 2: Design, architecture, and uses in the wild}},
  journal = {Science Robotics},
  year = {2022},
  volume = {7},
  number = {66},
  pages = {eabm6074},
  doi = {10.1126/scirobotics.abm6074},
}

@inproceedings{mellinger2011,
  author = {Mellinger, Daniel and Kumar, Vijay},
  title = {{Minimum snap trajectory generation and control for quadrotors}},
  booktitle = {2011 IEEE International Conference on Robotics and Automation},
  year = {2011},
  pages = {2520--2525},
  doi = {10.1109/icra.2011.5980409},
}

@article{wang2017,
  author = {Wang, Li and Ames, Aaron D. and Egerstedt, Magnus},
  title = {{Safety Barrier Certificates for Collisions-Free Multirobot Systems}},
  journal = {IEEE Transactions on Robotics},
  year = {2017},
  volume = {33},
  number = {3},
  pages = {661--674},
  doi = {10.1109/tro.2017.2659727},
}

@article{ames2017,
  author = {Ames, Aaron D. and Xu, Xiangru and Grizzle, Jessy W. and Tabuada, Paulo},
  title = {{Control Barrier Function Based Quadratic Programs for Safety Critical Systems}},
  journal = {IEEE Transactions on Automatic Control},
  year = {2017},
  volume = {62},
  number = {8},
  pages = {3861--3876},
  doi = {10.1109/TAC.2016.2638961},
}

@inproceedings{kushleyev2012,
  author = {Kushleyev, Aleksandr and Kumar, Vijay and Mellinger, Daniel},
  title = {{Towards A Swarm of Agile Micro Quadrotors}},
  booktitle = {Robotics: Science and Systems VIII},
  year = {2012},
  doi = {10.15607/rss.2012.viii.028},
}

@article{olfati2004,
  author = {Olfati-Saber, R. and Murray, R.M.},
  title = {{Consensus Problems in Networks of Agents With Switching Topology and Time-Delays}},
  journal = {IEEE Transactions on Automatic Control},
  year = {2004},
  volume = {49},
  number = {9},
  pages = {1520--1533},
  doi = {10.1109/tac.2004.834113},
}

@article{shi2022neuralswarm,
  author = {Shi, Guanya and H\"{o}nig, Wolfgang and Shi, Xichen and Yue, Yisong and Chung, Soon-Jo},
  title = {{Neural-Swarm2: Planning and Control of Heterogeneous Multirotor Swarms Using Learned Interactions}},
  journal = {IEEE Transactions on Robotics},
  year = {2022},
  volume = {38},
  number = {2},
  pages = {1063--1079},
  doi = {10.1109/tro.2021.3098436},
}

@article{du1999cvt,
  author = {Du, Qiang and Faber, Vance and Gunzburger, Max},
  title = {{Centroidal Voronoi Tessellations: Applications and Algorithms}},
  journal = {SIAM Review},
  year = {1999},
  volume = {41},
  number = {4},
  pages = {637--676},
  doi = {10.1137/S0036144599352836},
}

@article{schwager2011unifying,
  author = {Schwager, Mac and Rus, Daniela and Slotine, Jean-Jacques},
  title = {{Unifying geometric, probabilistic, and potential field approaches to multi-robot deployment}},
  journal = {The International Journal of Robotics Research},
  year = {2011},
  volume = {30},
  number = {3},
  pages = {371--383},
  doi = {10.1177/0278364910383444},
}

@inproceedings{breitenmoser2010nonconvex,
  author = {Breitenmoser, Andreas and Schwager, Mac and Metzger, Jean-Claude and Siegwart, Roland and Rus, Daniela},
  title = {{Voronoi coverage of non-convex environments with a group of networked robots}},
  booktitle = {2010 IEEE International Conference on Robotics and Automation},
  year = {2010},
  pages = {4982--4989},
  doi = {10.1109/robot.2010.5509696},
}

@article{smith2012persistent,
  author = {Smith, Stephen L. and Schwager, Mac and Rus, Daniela},
  title = {{Persistent Robotic Tasks: Monitoring and Sweeping in Changing Environments}},
  journal = {IEEE Transactions on Robotics},
  year = {2012},
  volume = {28},
  number = {2},
  pages = {410--426},
  doi = {10.1109/tro.2011.2174493},
}

@article{mathew2011ergodic,
  author = {Mathew, George and Mezi\'{c}, Igor},
  title = {{Metrics for ergodicity and design of ergodic dynamics for multi-agent systems}},
  journal = {Physica D: Nonlinear Phenomena},
  year = {2011},
  volume = {240},
  number = {4-5},
  pages = {432--442},
  doi = {10.1016/j.physd.2010.10.010},
}

@article{galceran2013survey,
  author = {Galceran, Enric and Carreras, Marc},
  title = {{A survey on coverage path planning for robotics}},
  journal = {Robotics and Autonomous Systems},
  year = {2013},
  volume = {61},
  number = {12},
  pages = {1258--1276},
  doi = {10.1016/j.robot.2013.09.004},
}

@article{chung2018swarm,
  author = {Chung, Soon-Jo and Paranjape, Aditya Avinash and Dames, Philip and Shen, Shaojie and Kumar, Vijay},
  title = {{A Survey on Aerial Swarm Robotics}},
  journal = {IEEE Transactions on Robotics},
  year = {2018},
  volume = {34},
  number = {4},
  pages = {837--855},
  doi = {10.1109/TRO.2018.2857475},
}

@article{zhao2018affine,
  author = {Zhao, Shiyu},
  title = {{Affine Formation Maneuver Control of Multiagent Systems}},
  journal = {IEEE Transactions on Automatic Control},
  year = {2018},
  volume = {63},
  number = {12},
  pages = {4140--4155},
  doi = {10.1109/tac.2018.2798805},
}

@article{rastgoftar2021correction,
  author = {Rastgoftar, Hossein and Kolmanovsky, Ilya V.},
  title = {{Corrections to ``Safe Affine Transformation-Based Guidance of a Large-Scale Multiquadcopter System''}},
  journal = {IEEE Transactions on Control of Network Systems},
  year = {2021},
  volume = {8},
  number = {4},
  pages = {1987},
  doi = {10.1109/tcns.2021.3127339},
}

@inproceedings{pimenta2008heterogeneous,
  author = {Pimenta, Luciano C. A. and Kumar, Vijay and Mesquita, Renato C. and Pereira, Guilherme A. S.},
  title = {{Sensing and coverage for a network of heterogeneous robots}},
  booktitle = {2008 47th IEEE Conference on Decision and Control},
  year = {2008},
  pages = {3947--3952},
  doi = {10.1109/cdc.2008.4739194},
}

@misc{patel2020urban,
  author = {Patel, Shivang and Hariharan, Senthil and Dhulipala, Pranav and Lin, Ming C. and Manocha, Dinesh and Xu, Huan and Otte, Michael},
  title = {{Multi-Agent Coverage in Urban Environments}},
  year = {2020},
  howpublished = {arXiv:2008.07436},
  doi = {10.48550/arXiv.2008.07436},
}

@misc{lee2011,
  author = {Lee, Taeyoung and Leok, Melvin and McClamroch, N. Harris},
  title = {{Control of Complex Maneuvers for a Quadrotor UAV using Geometric Methods on SE(3)}},
  year = {2011},
  howpublished = {arXiv:1003.2005, version 4},
  doi = {10.48550/arXiv.1003.2005},
}

@misc{elasslouj2022tracking,
  author = {El Asslouj, Aeris and Rastgoftar, Hossein},
  title = {{Quadcopter Tracking Using Euler-Angle-Free Flatness-Based Control}},
  year = {2022},
  howpublished = {arXiv:2212.01540},
  doi = {10.48550/arXiv.2212.01540},
}

@misc{crazyswarm2,
  author = {{Crazyswarm2 Contributors}},
  title = {{Crazyswarm2: A ROS 2 Testbed for Aerial Robot Teams}},
  howpublished = {Project documentation},
  url = {https://imrclab.github.io/crazyswarm2/},
  note = {Accessed 27 October 2026},
}

@misc{rosclock,
  author = {Foote, Tully},
  title = {{Clock and Time}},
  year = {2018},
  howpublished = {ROS 2 Design documentation},
  url = {https://design.ros2.org/articles/clock_and_time.html},
  note = {Accessed 27 October 2026},
}

@misc{bitcrazecontrollers,
  author = {{Bitcraze}},
  title = {{Controllers in the Crazyflie}},
  howpublished = {Crazyflie firmware documentation},
  url = {https://www.bitcraze.io/documentation/repository/crazyflie-firmware/master/functional-areas/sensor-to-control/controllers/},
  note = {Accessed 27 October 2026},
}

@misc{bitcrazestate,
  author = {{Bitcraze}},
  title = {{State estimation}},
  howpublished = {Crazyflie firmware documentation},
  url = {https://www.bitcraze.io/documentation/repository/crazyflie-firmware/master/functional-areas/sensor-to-control/state_estimators/},
  note = {Accessed 27 October 2026},
}

@book{bullo2009networks,
  author = {Bullo, Francesco and Cort\'{e}s, Jorge and Mart\'{i}nez, Sonia},
  title = {{Distributed Control of Robotic Networks: A Mathematical Approach to Motion Coordination Algorithms}},
  publisher = {Princeton University Press},
  year = {2009},
  url = {https://fbullo.github.io/dcrn/},
}

@inproceedings{tolstaya2020gnn,
  author = {Tolstaya, Ekaterina and Gama, Fernando and Paulos, James and Pappas, George and Kumar, Vijay and Ribeiro, Alejandro},
  title = {{Learning Decentralized Controllers for Robot Swarms with Graph Neural Networks}},
  booktitle = {Proceedings of the Conference on Robot Learning},
  series = {Proceedings of Machine Learning Research},
  volume = {100},
  pages = {671--682},
  publisher = {PMLR},
  year = {2020},
  url = {https://proceedings.mlr.press/v100/tolstaya20a.html},
}

@inproceedings{khan2020graph,
  author = {Khan, Arbaaz and Tolstaya, Ekaterina and Ribeiro, Alejandro and Kumar, Vijay},
  title = {{Graph Policy Gradients for Large Scale Robot Control}},
  booktitle = {Proceedings of the Conference on Robot Learning},
  series = {Proceedings of Machine Learning Research},
  volume = {100},
  pages = {823--834},
  publisher = {PMLR},
  year = {2020},
  url = {https://proceedings.mlr.press/v100/khan20a.html},
}

@misc{bitcrazemellingersource,
  author       = {{Bitcraze}},
  title        = {Crazyflie Firmware: Mellinger Controller Implementation},
  howpublished = {Source code},
  url          = {https://github.com/bitcraze/crazyflie-firmware/blob/master/src/modules/src/controller/controller_mellinger.c},
  note         = {Accessed 5 November 2026}
}
\end{document}